\documentclass[11pt]{article}
\usepackage[margin=1in]{geometry}
\usepackage[numbers]{natbib}
\usepackage{graphicx}
\usepackage{amsmath,amssymb}
\usepackage{booktabs}
\usepackage{array}
\usepackage{caption}
\usepackage[colorlinks=true,linkcolor=black,citecolor=black,urlcolor=blue]{hyperref}
\usepackage{url}

\newcommand{\ckpt}[1]{{\small\path{#1}}}
\title{Where Low-Bit VLA Policies Fail: Layer Isolation and Conditional Recovery on LIBERO-Spatial}
\author{Khagendra Khatri\thanks{Corresponding author: kkhatri7@horizon.csueastbay.edu. ORCID: \href{https://orcid.org/0009-0004-3935-5404}{0009-0004-3935-5404}} \\ California State University, East Bay \and Moayed Daniel Daneshyari \\ California State University, East Bay}
\date{December 19, 2026}

\begin{document}
\maketitle

\begin{abstract}
Which weights cause a robot policy to fail after quantization, and when does restoring them recover task success? We test vision--language--action policies in paired closed-loop episodes on LIBERO-Spatial using simulated weight-only quantization. In Cosmos Policy, symmetric per-channel four-bit rounding of the timestep embedder alone reduced success from 97/100 to 0/100 across two disjoint panels. On one 50-episode panel, quantizing only the first timestep projection yielded 0/50 successes, while quantizing only the second yielded 50/50. Keeping the first projection at reference precision while quantizing the other 453 eligible linear weight tensors recovered 48/50, compared with 49/50 at reference precision. Grouped four-bit rounding of all 454 tensors also reached 49/50. In OpenVLA-OFT, protecting the action-output projection raised four-bit success from 8/50 to 49/50 but left per-channel three-bit success at 0/50. In Octo-Small, quantizing the output projection alone eliminated success, while restoring it in the four-bit head recovered 23/50 against 35/50 at reference precision. These results show why testing a layer in isolation and measuring the benefit of protecting it answer different questions. The experiments assess sensitivity in simulation. Deployment speed and memory use remain unmeasured.
\end{abstract}

\section{Introduction}

A low-bit policy that fails every episode presents an attribution problem. An error in the final projection can affect the action directly, but an error in a conditioning signal can reach the same action through repeated computations. Conversely, matching the reference success count can conceal a change in which episodes the policy solves. We examine these possibilities first in Cosmos Policy, OFT, and Octo~\cite{cosmos,oft,octo}, using paired closed-loop evaluations on LIBERO-Spatial~\cite{libero}. VLAQuantBench already localized OFT sensitivity to \texttt{fc2} and demonstrated protection with the remaining 441 eligible linears at weight-only W3 on LIBERO-Long~\cite{vlaquantbench}. Our Spatial experiments measure paired protection effects at per-channel W4 and selected W3 recipes, and compare grouping and grid symmetry with \texttt{fc2} held at bf16.

Cosmos provides a direct test of the intuition that the last action-producing projection should receive special protection. Its video diffusion transformer has no separate action head. Actions are read out by averaging copies after the final projection. Quantizing that projection alone to four bits yields 50 successes in 50 episodes, while protecting it in an otherwise four-bit policy yields zero. Quantizing only the timestep embedder reproduces the full collapse on two seeds, and quantizing only its first linear map (\texttt{linear\_1}) reproduces it on the seed-7 panel (0/50, episode-identical to the two-map arm), while quantizing only its second map (\texttt{linear\_2}) leaves success at 50/50; protecting \texttt{linear\_1} alone in an otherwise four-bit policy restores 48/50. OFT exhibits a different pattern. Restoring its output projection recovers 41 paired successes at four bits, but the same protection fails to recover a single success under three-bit per-channel quantization. Native Octo-Small occupies an intermediate case in which the output projection is sensitive and its restoration is insufficient for full recovery.

These contrasts motivate a local account of sensitivity. A weight perturbation produces a directional error in the module output. Its effect on the action depends on the downstream gain in that direction and on how often and where the computation reuses the perturbed signal. Depth can moderate that gain in either direction. This account guides the choice of interventions. The experiments identify modules and configurations for which perturbations matter, without estimating a universal relation between depth and task success.

Our contributions are four empirical findings.

\begin{enumerate}
\item \textbf{Timestep conditioning localizes the Cosmos W4 failure.} Across two seeds, quantizing only the timestep embedder loses all 97 reference-successful episodes. On the seed-7 panel, quantizing only \texttt{linear\_1} loses all 49 reference successes (0/50; 49 episodes lost, 0 gained, $-98$pp $[-99.6,-86.9]$, $p=3.6\times10^{-15}$), so a single timestep-conditioning map is sufficient for the collapse. The second map is not: \texttt{linear\_2}-only quantization scored 50/50 (against C0: 0 lost, 1 gained, $+2$pp, $p=1.0$), so of the two timestep maps tested individually on seed~7, only \texttt{linear\_1} met the collapse criterion. Protecting \texttt{linear\_1} alone while quantizing all 453 other DiT linear weights (the all-but-\texttt{linear\_1} background) scored 48/50 (against C0: 2 lost, 1 gained, $-2$pp, $[-11.6,+7.1]$, $p=1.0$), a map-level rescue. Preserving all three embedders while quantizing the remaining weights retains 96 of those 97 pooled reference successes and gains two reference failures. Quantizing the input embedder alone yields 99 successes in 100 episodes.
\item \textbf{Output-layer protection has a configuration-dependent benefit.} Restoring OFT's \texttt{fc2} raises W4 success from 8 to 49 of 50. At W3 with per-channel rounding, restoration leaves both conditions at zero despite a measurable change in actions. At W3 with group-128 rounding, protection raises success from 36 to 50, while the protected per-channel condition remains at zero. With \texttt{fc2} held at bf16, group-128 W3 scored 46/50 with a symmetric grid and 50/50 with an asymmetric grid; the corresponding per-channel totals were 0/50 and 1/50. The matched unprotected cross-cells were not evaluated. In native Octo-Small, restoring the output projection recovers 23 of 50 against a reference of 35.
\item \textbf{Head recipes differ on a shared frozen backbone.} Diffusion, flow, and L1 heads trained on the same Octo-Small features show different losses under weight quantization. The initial full-precision comparison fails its predeclared gate. A diffusion rerun passes the gate and supports a conditional recipe effect. The prespecified cliff analysis does not support the proposed strict ordering diffusion $>$ flow $>$ L1.
\item \textbf{Grouping and calibration recover substantial W3 performance in the tested Octo L1 head.} Per-channel rounding yields zero successes and group-of-128 rounding yields 17 (18 in a first evaluation). Two GPTQ calibration draws yield 43 and 42, and two quantization-aware training runs yield 39 and 43, against a reference of 41. The paired outcomes support recovery from rounded W3. They establish neither equivalence to reference precision nor a ranking of GPTQ and quantization-aware training.
\end{enumerate}

Two additional policies bound the interpretation. In $\pi_{0.5}$, W3 quantization of the expert retains 47 of 50 successes against 49 at reference precision, while quantizing the vision--language model yields 31~\cite{pi05}. In OpenVLA, W4 and reference precision each yield 41 successes, with five episodes lost and five gained~\cite{openvla}. Even within the Octo family, Octo-Base yields 41 W4-all successes against 37 at reference precision. Its checkpoint has 190k training steps compared with 60k for Octo-Small, so the comparison cannot isolate model size.

\section{Related Work}

Quantization of vision--language--action policies has been studied in QVLA, $\Omega$-QVLA, Mix-QVLA, AGQ, VLAQuantBench, LoopQ, QuantVLA, SACQ, Q-WAM, HBVLA, ActQuant, QbD-VLA, and QCRL~\cite{qvla,omegaqvla,mixqvla,agq,vlaquantbench,loopq,quantvla,sacq,qwam,hbvla,actquant,qbdvla,qcrl}, with adjacent recovery and augmentation work in the LoopQ on-policy pipeline, SQIL, and RoCoDA~\cite{loopqpipe,sqil,rocoda}. These works mostly propose quantizers, allocators, or recovery training. We introduce no quantizer. Our contribution is controlled sensitivity science: scope-matched only/protect interventions with paired closed-loop endpoints that identify which modules cause failure, when protection recovers it, and when it does not. The paragraphs below position each finding against the closest mechanism-level prior work.

On the tested panels, weight-only W4 protection suffices for the rescue (8 to 49, 41 paired gains, no losses), the rescue fails at per-channel W3, and it returns at group-128 W3. The VLAQuantBench observation is therefore refined rather than contradicted: \texttt{fc2} sensitivity is real at W4, but protection value is a property of the surrounding precision and recipe, not of the tensor alone. The one unresolved cross-study gap is $\pi_{0.5}$ per-channel W3 (VLAQuantBench 0/200 versus our 30/50), which Section~\ref{sec:bounding} retains as a reproducibility observation after grid, scope, and cadence audits.

Allocator methods assign precision from action-relevance scores. ActQuant allocates per-matrix bit widths by contribution to action prediction and re-optimizes per-block scales with action-aware curvature, quantizing the backbone at sub-4-bit budgets while keeping the projector and action head at higher precision~\cite{actquant}. AGQ similarly guides ultra-low-bit allocation by action sensitivity~\cite{agq}. QbD-VLA instead selects weight and activation bit widths directly from short closed-loop task-success evaluations, and shows that group effects interact strongly: two $\pi_{0.5}$ action-head groups costing 1.0 and 5.5 success points alone cost 97.5 points together~\cite{qbdvla}. Our measurements are complementary to all three. Closed-loop only/protect contrasts supply the observed intervention effects at the tested scopes and grids that proxy scores approximate: at per-channel W3, protecting OFT's \texttt{fc2} left success at 0/50, and on the tested $\pi_{0.5}$ checkpoint language-only W3 reproduced 13 of the 18 VLM-scope losses. Conversely, ActQuant's design choice to keep the action head at higher precision is consistent with our head-localized cliffs, and QbD-VLA's interaction result independently motivates our scope-matched paired design: single-module scores cannot be summed across scopes, which is why every protection claim below is stated for a named scope and grid. Module attributions of the kind reported here (Cosmos timestep embedder, OFT \texttt{fc2}, Octo \texttt{Dense\_1}, $\pi_{0.5}$ language prefix) can serve as priors or group definitions for such allocators; testing that use is future work, not a claim of this manuscript.

For diffusion-transformer action heads, $\Omega$-QVLA compresses backbone and DiT head uniformly to W4A4 using a composite SVD--Hadamard rotation and per-step DiT activation scaling, motivated by activation dynamic-range drift across denoising steps~\cite{omegaqvla}. Our Cosmos result concerns the complementary, weight-side locus: with activations at bf16, quantizing only the timestep-conditioning weights at per-channel W4 eliminates all reference successes, and sampler replay in the all-but-terminal-projection background (C2) shows a coherent error already present at the first denoiser call; that replay does not by itself identify which quantized module produced the shift. The two results motivate related questions about timestep conditioning but identify different failure variables---activation ranges that drift by step versus conditioning weights whose perturbation is reused at every step. They suggest distinct mitigations: per-step activation scaling and rotation on the $\Omega$-QVLA side; protecting or recalibrating the conditioning maps on ours; the map split is resolved on seed~7, since \texttt{linear\_1} alone is sufficient for the collapse and \texttt{linear\_2} alone is not (Section~4); the timestep range and modulation path remain open. Whether step-aware weight treatment mitigates the Cosmos cliff without protecting \texttt{linear\_1} remains an open question (Appendix~G, Q1/Q10), not an established result. QuantVLA's scale-calibrated selective quantization of backbone and DiT head~\cite{quantvla} makes the same prediction testable from the allocation side: an open question is whether a selective quantizer can preserve success with \texttt{linear\_1} inside the quantized scope. Successful four-bit Cosmos policies already exist under calibrated recipes: SteerQuant reports W4A8/W4A4 Cosmos-Policy LIBERO success within 0.8 points of bf16 using action-guided channel scaling and per-step activation calibration~\cite{steerquant}, and LAQ reports W4A4KV4 Cosmos-Policy success on LIBERO-Plus within 1.2 points of the 16-bit model~\cite{laq}. Those results concern deployable recipes with activation (and, for LAQ, KV-cache) quantization and calibration; they do not isolate which single weight tensor carries the per-channel weight-only failure. General timestep sensitivity in diffusion quantization is also established precedent: TFMQ-DM isolates temporal modules for time-step-specific calibration in image diffusion~\cite{tfmqdm}, and time-information precalculation removes time-projection layers from the quantized network in Stable Diffusion~\cite{efficiencyfidelity}. The claim here is therefore not that timestep conditioning is sensitive in general, but the exact closed-loop contrast in this checkpoint: the first timestep map alone is sufficient for collapse, the second alone is not, and protecting the first alone rescues in the all-but-\texttt{linear\_1} background (Section~4).

LoopQ evaluates quantizers under a fair closed-loop protocol---same checkpoint, layers, and engine---and finds that the reported perturbation evaluation exposed greater losses than standard LIBERO in the tested comparisons (1.5--4.3 points), that plain RTN matches calibrated methods at 4 bits under matched scope, and that real low-bit speed gains are weak or absent on several hardware paths~\cite{loopq}. Three consequences apply here. First, our LIBERO-Spatial panels likely understate losses relative to perturbed evaluation, so the localized sites require a LIBERO-Plus robustness check before any robustness reading (Appendix~G, Q4). Second, LoopQ's scope discipline is the same discipline our scope-matched controls enforce; apparent method differences that vanish under matched scope (our NF4-versus-RTN comparison) should be read as scope effects. Third, LoopQ's latency findings reinforce our scope restriction: fake-quantized arms license sensitivity claims only, and even real low-bit deployment does not guarantee speedups.

A second LoopQ line of work, the on-policy pipeline of Chen et al., is the closest overlap with the failure signature reported here and deserves separate positioning~\cite{loopqpipe}. Feeding identical inputs to full-precision and 2-bit $\pi_{0.5}$ across 19 policy calls, that study finds the action expert's attention readout displaced by a nearly constant offset at every call, then repairs it by calibrating on states the quantized policy itself visits and fine-tuning lookup tables and scales to match the full-precision teacher's readout and action-generation velocity. That is teacher matching: discover a persistent bias and fine-tune to match the FP readout and action-generation velocity. It does not test whether the bias is specific to the rounding fault, that is, whether the actual quantization perturbation does more damage than a matched perturbation of the same size, or whether removing that one component rescues behavior. Three further lines of work approach the same territory from other sides. SQIL identifies mission-critical states, including grasping and releasing, by a saliency score and upweights them in quantization-aware training~\cite{sqil}; the saliency is a measured sensitivity, not a causally verified fault. RoCoDA intervenes on the scene rather than the network, modifying task-irrelevant state subsets without changing the action label and applying SE(3) transforms to object poses with correspondingly adjusted actions~\cite{rocoda}. Q-WAM scores activation directions by downstream action sensitivity across denoising steps and uses those scores for protection~\cite{qwam}, and QCRL improves low-bit policies from rollout outcomes~\cite{qcrl}. A specificity test would compare the realized rounding residual with perturbations matched for dose and structure, and test whether selective removal improves behavior relative to sham removal; that test is future work here, not a result. The contribution claimed here is narrower and complementary: paired only/protect interventions that test sufficiency of damage and sufficiency of repair separately, and, in the directional probe reported in Appendix~G (Q9), a correction direction inferred from two head recipes that prospectively predicted signed gripper-action response in a held-out head (primary effect $+0.176$ in episode gripper-close fraction versus norm-matched random directions; Appendix~G, Q9, gives the fit, sample, and control effects). Whether a verified fault of this kind can select training examples better than saliency weighting or untargeted scene shifts is proposed as future work below, not claimed here.

Recovery training has its own axis. QCRL shows across five VLA models that imitation-objective QAT improves over PTQ but leaves long-horizon and distribution-shift gaps, and that outcome-aware offline reinforcement learning from rollout outcomes closes much of the remaining gap~\cite{qcrl}. Our Octo L1 result sits inside that picture rather than against it: on an in-distribution Spatial panel, calibration-aware rounding (GPTQ) and imitation-objective QAT both recover W3 success on this panel. QCRL's diagnosis predicts that the recovery observed for both approaches need not survive long-horizon or shifted evaluation, where rollout success and partial completion carry information that per-step action matching ignores. We therefore claim recovery of closed-loop success on the tested panel, not recovery of robustness. Activation-aware weight quantization, smoothing for weight-and-activation quantization, NormalFloat representations, and reconstruction-based post-training quantization provide the numerical precedents for our interventions~\cite{awq,smoothquant,bnb,gptq}. Our closed-loop endpoint distinguishes reduction of a local numerical error from recovery of a previously successful episode, which is the distinction both LoopQ's perturbation results and QCRL's outcome-aware training insist on.

The policies also differ in what constitutes an action-producing module. Cosmos Policy uses a video diffusion transformer and a copy-average readout~\cite{cosmos}. OFT exposes an output projection within a fused architecture~\cite{oft}. Octo provides a backbone on which alternative action heads can be trained~\cite{octo}. The 18-layer expert in $\pi_{0.5}$ and the action tokens in OpenVLA define different intervention scopes again~\cite{pi05,openvla}. Of the policies studied here, Octo permits the controlled head-recipe comparison. Cross-policy observations establish the range of behaviors encountered on LIBERO~\cite{libero}, while within-policy interventions support the attribution claims.

\section{Method}

\subsection{Experimental contract and unit of comparison}

Table~\ref{tab:contract} specifies, for each comparison family, the policy and checkpoint, action-production path, eligible tensors and quantized scope, quantizer, action cadence or sampler steps, evaluation panel and seeds, reference-precision condition, and applicable predeclared criteria. Unless specified otherwise, each condition uses weight-only fake quantization and 50 paired LIBERO-Spatial episodes at evaluation seed~7 (10 tasks $\times$ 5 fixed initial states, inits 0--4). A pair consists of the same evaluation episode under two weight configurations. Each policy acts closed loop, so after its actions diverge, subsequent observations may also diverge. Episode pairing controls the evaluation case without imposing a common trajectory. Arms were accepted only with a complete 50-episode grid and zero episode errors.

Reference precision means the checkpoint's stated evaluation precision, including bf16 for OFT, $\pi_{0.5}$, OpenVLA, and Cosmos, and FP32 for native Octo. The seed-7 reference counts are 49 for Cosmos, 50 for OFT, 35 for native Octo-Small, 49 for $\pi_{0.5}$, 41 for OpenVLA, and 37 for Octo-Base. The OFT bf16 reference was evaluated on the same seed-7 panel with per-episode outcomes recorded (50/50, zero episode errors), so every OFT contrast against bf16 is paired at the episode level. The alternative Octo heads have their own reference rollouts. For the replicated Cosmos conditions, seed~8 contributes a second 50-episode panel (inits 5--9, disjoint) with 48 reference successes. We pool those panels only for conditions evaluated on both, and label pooled counts as such. OFT's LIBERO-10 comparison has its own bf16 reference count of 48 and is reported separately from Spatial.

\begin{table}[htbp]
\centering
\caption{Experimental contract. All primary arms are LIBERO-Spatial, 50 paired episodes, seed 7 (inits 0--4) unless noted. ``Reference'' is the full-precision (FP/bf16) success count on the same panel. Fake quantization writes dequantized values back in the original dtype; activations are never quantized.}
\label{tab:contract}
\footnotesize
\setlength{\tabcolsep}{3pt}
\resizebox{\textwidth}{!}{%
\begin{tabular}{@{}p{2.2cm}p{3.1cm}p{3.4cm}p{2.6cm}p{1.6cm}p{2.3cm}@{}}
\toprule
Policy / checkpoint & Action production & Scopes tested & Quantizers & Reference & Predeclared gates \\
\midrule
Cosmos Policy, Predict2-2B LIBERO & Video DiT; 16$\times$7 chunk tiled 112$\times$; 5 EDM steps; copy-average readout via \texttt{final\_layer.linear} (131,072w) & All (454 tensors), final-only, embedders (3), blocks 0--26 (432), windows, t-/x-embedder splits, \texttt{linear\_1}-only (T1A), \texttt{linear\_2}-only (T1B), protect-\texttt{linear\_1} (P1) & Per-channel RTN W8/W6/W5/W4; g128 W4 & 49 (seed 7), 48 (seed 8) & C0 gate $\geq$45/50 \\
OFT (OpenVLA-OFT 7B Spatial; LIBERO-10) & L1 regression head; \texttt{fc2} $7\times4096$ (28,672w) & All (450 tensors), head (4), backbone (446), benchmark tensor list (442/441), W2 factorial & Per-channel RTN W8--W2; g128 asym. W3; protected W3 cross-cells: g128 symmetric and per-channel asymmetric; NF4 & 50; 48 (L10) & Holm families; material rescue $\geq$10 net \\
Native Octo-Small step-60000 & Diffusion MLP head (20 DDPM steps); \texttt{Dense\_1} $256\times28$ (7,168w) & All, head (10 arrays), backbone, single-block restore/quantize & Per-channel RTN W8/W6/W4; g32 & 35 & Two-suite criterion \\
Octo head swap (frozen Small-60000) & Retrained diffusion (20 steps) / flow (10 Euler) / L1 (1 pass) & Head-only H; head+projection-protected HP; backbone; random subsets & Per-channel RTN W6--W2; g128 W3 (recovery) & 37/43/41 (seed 0) & FP gate $\leq$10pp; cliff $\geq$20pp + Bonferroni; QAT gates \\
$\pi_{0.5}$ openpi LIBERO & Flow expert (18 layers); 10-action chunks, execute 5/replan, 10 Euler steps & All (456 linears), expert (167), VLM (289), language (126), vision+proj (163) & Per-channel RTN W8/W4/W3/W2; torchao int4 & 49 & Staged gates; 5-episode pilot; $\leq$34 stopping rule \\
OpenVLA base 7B Spatial & Discrete action tokens (CCE); LM head 131M & All, LM-head-only, backbone-only & Per-channel RTN W8/W4; NF4 & 41 & --- \\
Octo-Base step-190000 & Diffusion head (scale/checkpoint control) & All, head & Per-channel RTN W4 & 37 & --- \\
\bottomrule
\end{tabular}}
\\{\footnotesize LIBERO-10 arms use the same 10$\times$5 paired design on that suite.}
\end{table}

Table~\ref{tab:glance} collects every headline claim with its panel, denominator, predeclared gate, and verdict, so that no claim needs to be read without the evidence base that supports it.

\begin{table}[htbp]
\centering
\caption{Claims at a glance. Every denominator is paired LIBERO-Spatial episodes (seed 7, inits 0--4) unless a pooled or second panel is stated. Gates were predeclared before the corresponding arms were evaluated; a failed gate yields \textsc{Unresolved}, not absence of effect.}
\label{tab:glance}
\scriptsize
\setlength{\tabcolsep}{3pt}
\resizebox{\textwidth}{!}{%
\begin{tabular}{@{}p{3.6cm}p{3.2cm}p{3.4cm}p{4.2cm}@{}}
\toprule
Claim & Panel / denominator & Gate or rule & Verdict \\
\midrule
Cosmos W4 failure localizes to \texttt{linear\_1} (T1A sufficient, T1B not; P1 protect-\texttt{linear\_1} rescue; R1 embedder rescue) & Pooled $n=100$ (seeds 7+8); C0 97/100, T1 0/100, X1 99/100, R1 98/100; seed 7: T1A 0/50, T1B 50/50, P1 48/50 & C0 reference gate $\geq$45/50 per panel (49, 48: pass); T1B not-sufficient $\geq$45/50; P1 rescue $\geq$45/50 (prespecified) & Supported at single-map resolution on seed 7: of the two timestep maps tested individually, \texttt{linear\_1} alone was sufficient; protecting it alone rescues in the all-but-\texttt{linear\_1} background \\
OFT \texttt{fc2} protection is configuration-dependent; with \texttt{fc2} protected, grouped W3 recipes recover and per-channel W3 recipes do not & $n=50$ per arm; W4 8$\to$49, g128 W3 36$\to$50, per-channel W3 0$\to$0, W2 \texttt{fc2}-only 50$\to$0; decoupling (fc2 protected): g128-symmetric 46/50, per-channel-asymmetric 1/50 & Material rescue $\geq$10 net successes; Holm families; Q2 granularity criterion: G128S-P $\geq$45/50 and PCA-P $\leq$5/50 & Rescue at W4 (41 gains/0 losses) and g128-asymmetric W3 (14/0); both per-channel symmetric W3 arms 0/50; quantizing \texttt{fc2} alone at per-channel W2 sufficient for 0/50 vs.\ 50/50 bf16 (no protected-W2 rescue claim) \\
Native Octo \texttt{Dense\_1} sufficiency and partial rescue & $n=50$; B3 (\texttt{Dense\_1} only) 0/50, B2 (restored) 23/50 vs.\ FP 35/50 & B1 screen (2,048 windows) selects block; rollouts confirm & Quantizing \texttt{Dense\_1} alone sufficient for collapse (0/50 vs.\ FP 35/50); protecting it in the otherwise-W4 head recovered 23/50 (19 FP successes retained, 4 gained); partial rescue only \\
Head recipe changes W4 tolerance on shared frozen backbone & $n=50$ per head; seed-0 FP 37/43/41, W4 0/29/40 & FP gate: spread in FP reference success rates $\leq$10pp; cliff: Bonferroni lower bound $\geq$20pp loss & Seed-0 \textsc{Unresolved} (FP reference-success spread 12pp); conditional \textsc{Establish} with prespecified seed-1 diffusion (spread 4pp). Diffusion crosses W4; flow unresolved at W4, crosses W3; L1 crosses W3 \\
W3 L1 cliff is a recipe cliff (GPTQ/QAT recovery) & $n=50$; FP 41, per-channel W3 0, g128 RTN 17 & Recovery gates: $\geq$35 successes and $\geq$5 net over the PTQ control (specified in advance) & Both GPTQ draws and both QAT runs cleared the gates, with totals near the FP reference; grouping alone (17) fails. No FP equivalence established; GPTQ/QAT unranked \\
$\pi_{0.5}$ W3 deficit reproduced mainly by language-prefix quantization & $n=50$; bf16 49, language-only W3 33, vision+projector 48 & Staged gate sequence with stopping rule & Language-only W3 shared 13 of 18 VLM-scope losses; vision+projector near reference on this panel; categorical exclusion of vision not established \\
OpenVLA W4 equal observed totals with outcome turnover & $n=50$; bf16 41, W4-all 41, 10 discordants (5 lost, 5 gained) & --- (descriptive; margin replay $n=30$ step-zero records) & Equal observed totals (41/50 both arms, 5 lost / 5 gained) with 71\% teacher-forced action-token flips at step zero, present in all 30 observations and at 46\% even in the highest-margin tercile; multi-step trajectory replay not yet run (Q6) \\
\bottomrule
\end{tabular}}
\\{\footnotesize OFT bf16 contrasts are paired at the episode level (50/50 reference).}
\end{table}

A directional correction probe (Appendix~G, Q9) is reported separately from Table~\ref{tab:glance}: a teacher-gradient direction fitted on L1 and flow heads predicted signed gripper response in held-out diffusion seed 1 (50 episodes, inits 5--9; primary $+0.176$ episode close-fraction versus eight norm-matched random directions, task-t95 $[0.122,0.230]$), while the student-level added-value criterion was not met (42 vs.\ 44/50) and the predeclared first-12-replan rescue test remains incomplete.

\subsection{Weight grids, scopes, and recovery interventions}

W$b$ denotes a $b$-bit weight grid. Fake quantization maps eligible weights to representable levels and uses their reconstructed values in the policy computation. Activations retain the evaluation precision. Round-to-nearest (RTN) assigns each eligible weight to its nearest grid value. The per-channel symmetric grid uses $s_j = \max_i |w_{ij}|/q_{\max}$ with $q_{\max}=2^{b-1}-1$ (W4: 7, W3: 3, W2: 1, ternary), clipping to $[-q_{\max}, q_{\max}]$ with round-half-to-even in fp32. Grouped quantization (g128) shares grid parameters within groups of 128 weights; the original g128 arms use an asymmetric zero-inclusive grid, so granularity and grid symmetry vary together there. Two additional protected arms separate them for the protected OFT W3 recipes: group-128 symmetric (G128S-P) and per-channel asymmetric (PCA-P) on the same 441-tensor list with \texttt{fc2} protected. NF4 uses a four-bit NormalFloat codebook~\cite{bnb}; its OFT comparison uses a scope-matched RTN control. These interventions measure the behavioral consequences of weight reconstruction. They provide no measurements of packed storage, memory consumption, kernel latency, or deployed throughput, and we make no such claims for fake-quantized arms.

An \emph{all} condition quantizes the eligible weights specified for that policy. An \emph{only} condition quantizes the named subset with the complement at reference precision. A \emph{protect} or \emph{restore} condition evaluates the complementary intervention, preserving the named subset at reference precision within the stated quantized scope. The two directions answer different questions. A module-only failure establishes that perturbing the module suffices for failure in that configuration. Its restoration measures the recoverable benefit when errors elsewhere remain present. We state the scope explicitly because the complement of an output projection within a head differs from its complement within an entire policy. Every sufficiency statement in this manuscript is indexed by checkpoint, bit width, grid (per-channel or grouped, symmetric or asymmetric), scope, and evaluation panel: ``module $M$ is sufficient for failure'' means that quantizing $M$ alone, under that grid at that width on that panel, eliminated the stated successes. Sufficiency at one width does not transfer to another width or grid by logic alone---the OFT \texttt{fc2} results below show rescue, non-rescue, and independent sufficiency at W4, per-channel W3, and W2 within one checkpoint---and Appendix~D indexes every intervention code used below.

For W3 recovery in the Octo L1 head, we compare direct rounding with GPTQ, which uses calibration activations to choose quantized weights that reduce layer-output reconstruction error~\cite{gptq}, and with quantization-aware training (QAT), which updates parameters with simulated quantization in the training computation. We retain both GPTQ calibration draws and both QAT outcomes. Grouped RTN yielded 18 successes in a first evaluation and 17 in a repeat evaluation; paired comparisons use the 17-success repeat.

\subsection{Module isolation and local action sensitivity}

For a linear module with input $x$, let $\Delta W$ be the change from its reference weights to their quantized reconstruction. At a fixed reference input, the local output perturbation is $\Delta W x$. If $J$ is the Jacobian of the downstream action with respect to that module output along the reference computation, the first-order change is
\[
    \delta a \approx J\,\Delta W x .
\]
Even at comparable $\lVert\Delta W x\rVert$, the action error depends on directional gain. For repeated uses of a perturbed module, the corresponding linearization accumulates terms $J_k\Delta W x_k$ over uses $k$. Their contributions can reinforce or attenuate one another. Depth therefore has no guaranteed sign as a moderator. The approximation concerns local action sensitivity. Discrete readouts and closed-loop success require direct measurement.

Cosmos uses five EDM sampling steps and reads out actions by averaging copies after \texttt{final\_layer.\allowbreak linear}, which contains 131,072 weights. We test that projection in both isolation directions, separate embedders from transformer blocks, examine block windows, and separate the input and timestep embedders. Copy-mean RMS and sampler replay provide action-path diagnostics alongside success. For OFT, we isolate the 28,672-weight \texttt{fc2} projection and vary bit width and grouping. For native Octo-Small, an open-loop action-error screen on 2,048 validation windows selects a head block; closed-loop rollouts then test restoration, quantization of that block alone, and a random-restoration control. Block selection used the screen only, so the rollouts are held-out confirmation at the level of block choice, though they share the Spatial suite and evaluation seed.

\subsection{Shared-backbone head comparison and predeclared gates}

Octo is the only clean head-swap testbed among the policies studied: it pairs a single transformer backbone with a small, separate action head and a released frozen backbone. OFT's head is fused into the vision--language model, $\pi_{0.5}$'s head is an 18-layer expert network, OpenVLA uses its language-model head to predict action tokens, and Cosmos has no action head. We therefore froze the Octo-Small step-60000 backbone, cached readout features for 52,970 Spatial demonstration windows from 432 episodes (the cache splits into 45,671 training windows, 6,153 validation windows from held-out trajectories, and 1,146 padded-tail windows that are dropped; Appendix~E), and trained diffusion (DDPM noise prediction, 20 sampling steps), rectified-flow (10 Euler steps), and L1 heads from scratch on the identical 45,671 training windows for 30,000 steps (batch 256, AdamW, lr $10^{-3}$ cosine). Diffusion and flow each have 1,697,792 eligible elements; L1 has 1,678,336. The treatment bundles architecture, objective, trained weights, and inference procedure together, so the design identifies a head-\emph{recipe} effect on this backbone, not a loss-specific causal effect and not a universal ordering.

The prespecified \textsc{Establish} rule requires each FP head to solve at least 15/50 episodes, the spread in FP reference success rates across heads to be at most 10 percentage points (pp), diffusion degradation to exceed both L1 and flow degradation by at least 5pp with paired-bootstrap intervals excluding zero, and head-minus-control separation of at least 5pp with no random-subset control seed within 5pp of head degradation. Gate failure yields \textsc{Unresolved}, not absence of effect. A second diffusion training seed was prespecified under the original rule. For the cliff analysis, the prespecified criterion defines loss $D(b)$ as the paired FP-minus-arm success difference; a width is \emph{crossing} if the lower bound of its Bonferroni-adjusted (30 cells) Newcombe interval is at least 20pp, \emph{retained} if the upper bound is below 20pp, and \emph{unresolved} otherwise. The strict ordering diffusion $>$ flow $>$ L1 is supported only if every interval-compatible triple satisfies it.

\subsection{Paired inference and predeclared versus post-hoc analyses}

For each intervention relative to its stated comparator on a panel of $n$ episodes, we count losses $L$ (success only under the comparator) and gains $G$ (success only under the intervention). The paired success difference in percentage points is $100(G-L)/n$. In the text we spell out both counts (``$L$ lost, $G$ gained''); Appendix~A instead labels each column by condition (A-only/B-only), with both-pass and both-fail counts. Intervals for paired differences are Newcombe method-8 95\% intervals~\cite{newcombe1998paired}; tests are exact two-sided McNemar. Where bootstrap intervals are reported, the resampling unit is the paired episode (cross-head contrasts) or the whole task (task-cluster sensitivity, because episodes within a task are not independent), with 20,000 resamples, percentile 2.5/97.5 bounds, and fixed seeds recorded with the analysis scripts. Equal counts and $p=1.0$ do not establish equivalence; an equivalence claim requires the whole paired interval to lie inside a prespecified margin. Holm correction is applied within prespecified comparison families (protection tests and primary comparisons); follow-ups outside those families are labeled exploratory.

Predeclared elements include the two-suite criterion, the \textsc{Establish} rule and FP gate, the seed-1 diffusion replication, the cliff criterion and multiplicity families, the Cosmos reference gate, the staged $\pi_{0.5}$ evaluation sequence with its stopping rule, and the QAT recovery criteria (at least 35 successes and at least 5 net successes over the g128 PTQ control), which were specified before the PTQ control result was evaluated. Post-hoc or exploratory elements include the B1 block screen (used for selection, with rollout confirmation), the Cosmos block-window ordering, the weight-geometry screen, the OpenVLA margin replay and its margin/dimension analysis (initial observations only), and follow-up arms whose tensor lists were chosen using earlier results. We keep failed gates, failed rescues, and fake-quant limits in the main text rather than relegating them to an appendix.

\begin{figure}[htbp]
\centering
\includegraphics[width=\textwidth]{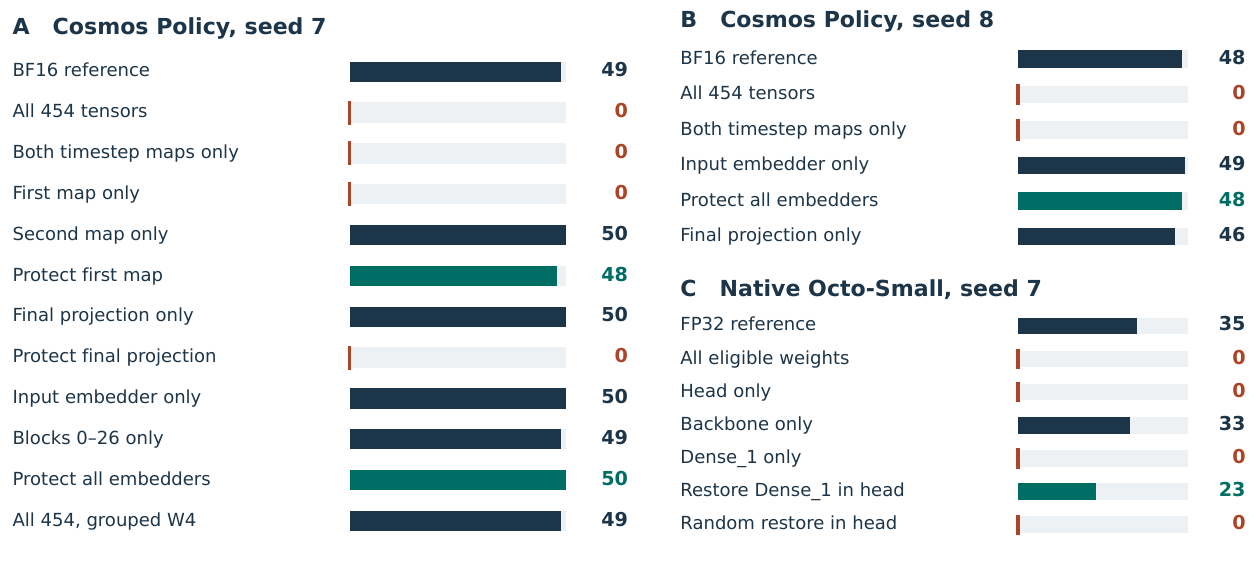}
\caption{Successful LIBERO-Spatial episodes out of 50 per condition. We simulate symmetric per-channel four-bit weight quantization except for the references and the asymmetric grouped W4 comparison (group size 128). (A) Cosmos Policy, seed 7: quantizing the first timestep map alone (T1A) yielded 0/50, quantizing the second alone (T1B) 50/50, and protecting the first while quantizing the other 453 tensors (P1) recovered 48/50; the terminal projection was neither sufficient nor necessary for failure. (B) Cosmos Policy, seed 8: quantizing both timestep maps eliminated success on the second panel; the individual maps were tested only on seed 7. (C) Native Octo-Small, seed 7: quantizing only \texttt{Dense\_1} reproduced collapse and restoring it in the quantized head recovered 23/50.}
\label{fig:localization}
\end{figure}

\begin{figure}[htbp]
\centering
\includegraphics[width=\textwidth]{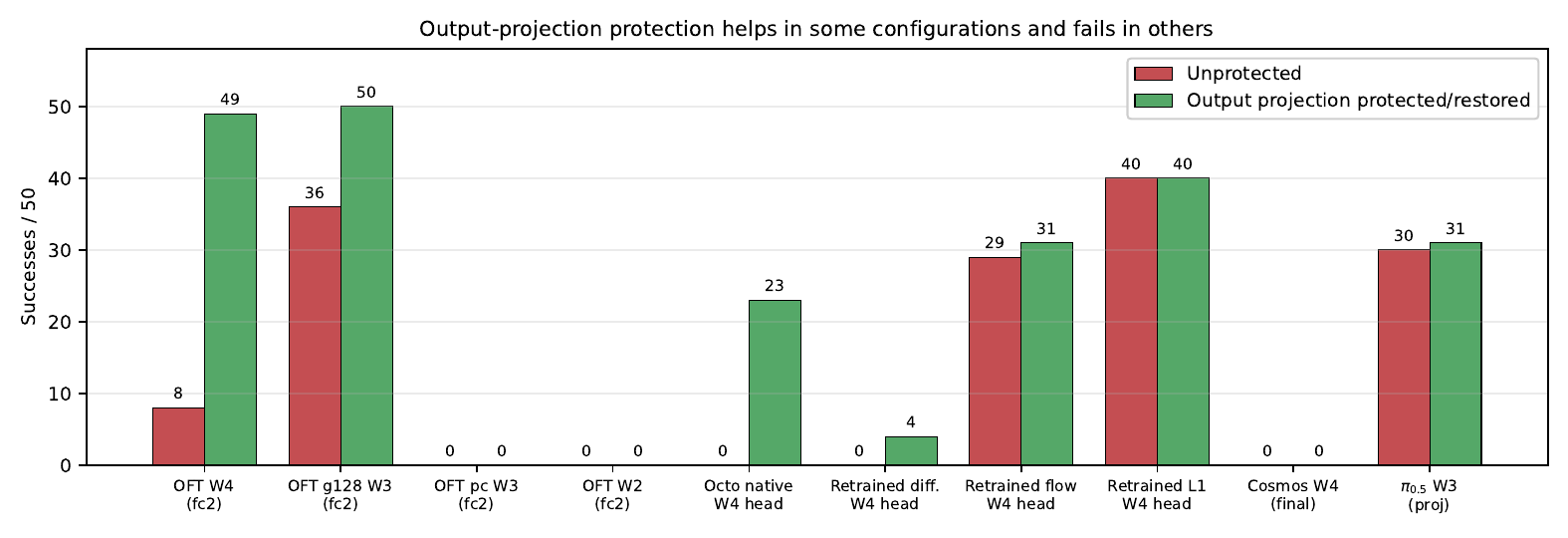}
\caption{Conditional protection. Paired OFT conditions compare the same recipe before and after \texttt{fc2} protection: 8 to 49 successes at per-channel W4, 36 to 50 at group-128 asymmetric W3, and 0 to 0 at per-channel symmetric W3. G128S-P and PCA-P were evaluated only with \texttt{fc2} protected. Protection rescues OFT at W4 and at group-128 W3 (grouped-symmetric 46/50; per-channel-asymmetric 1/50), fails at per-channel W3, partially rescues native Octo, does not move retrained-head cliffs, and is a null aggregate rescue for Cosmos (final projection) and $\pi_{0.5}$ at W3. See text for paired discordant counts.}
\label{fig:protection}
\end{figure}

\begin{figure}[htbp]
\centering
\includegraphics[width=\textwidth]{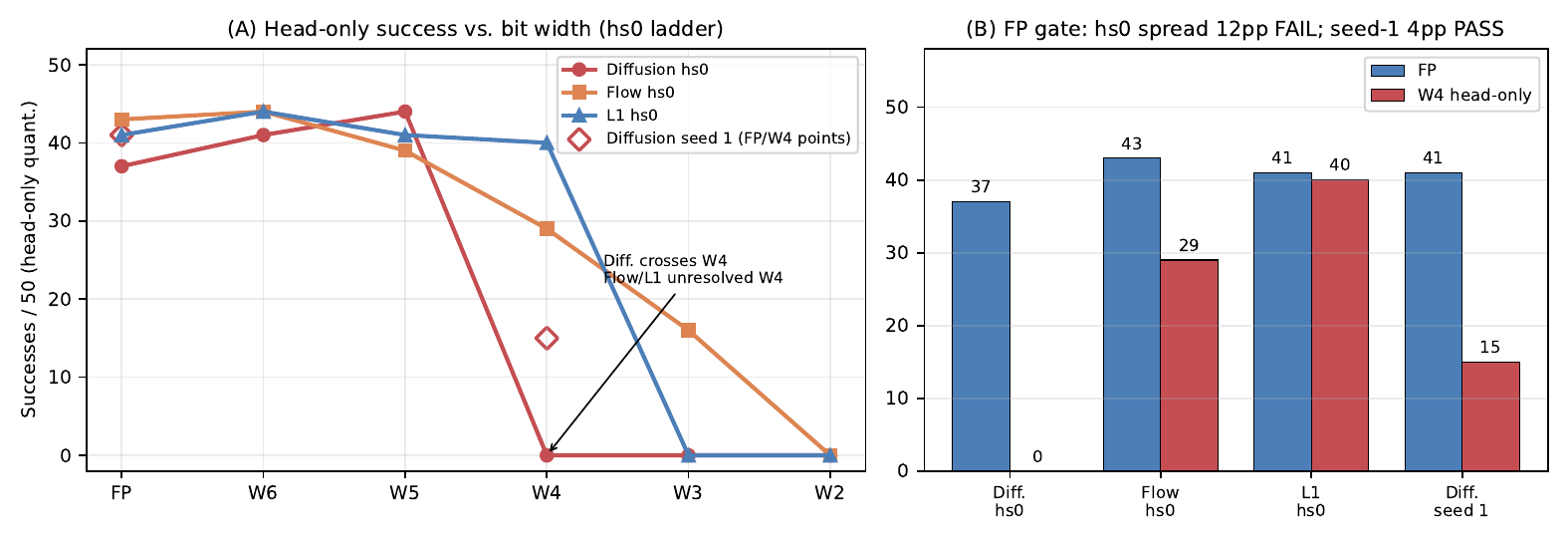}
\caption{Head recipes on the shared frozen Octo backbone. (A) Head-only success versus bit width for the seed-0 heads, with the seed-1 diffusion FP/W4 points. Under the prespecified Bonferroni criterion, diffusion crosses at W4 while flow and L1 are unresolved at W4 and cross at W3. (B) Full-precision gate: the seed-0 spread in FP reference success rates is 12pp and fails the 10pp gate (\textsc{Unresolved}); with the prespecified seed-1 diffusion head the spread is 4pp and passes (conditional \textsc{Establish}). Measured points only; connecting lines are visual guides, not interpolation.}
\label{fig:heads}
\end{figure}

\section{Cosmos: timestep conditioning localizes the W4 failure}

Across two disjoint panels, quantizing the two Cosmos timestep-conditioning tensors at per-channel W4 was sufficient to eliminate all 97 reference successes; on the seed-7 panel, quantizing \texttt{linear\_1} alone was likewise sufficient (0/50). Keeping the embedders in full precision while quantizing 451 other tensors recovered 96 of those 97 successes (Figure~\ref{fig:localization}, Cosmos panels). We report counts out of 50 per evaluation seed. The reference (C0) succeeded on 49 episodes at seed~7 and 48 at seed~8, whereas W4 on all 454 tensors (C1) scored 0 at both seeds. Protecting the terminal projection (C2) left all 50 paired episodes unsuccessful under both C1 and C2. Quantizing only the terminal projection (C5) scored 50 and 46. Thus, at W4 the terminal projection was neither sufficient nor necessary for the all-tensor failure. Other quantization settings also avoided collapse on the seed-7 panel: W8 (C3), W6, W5, and group-128 W4 (G4) scored 49, 50, 49, and 49, respectively. The per-channel cliff therefore lies between W5 and W4. Grouped W4 recovered 49/50 with all 454 tensors quantized, so protecting \texttt{linear\_1} is not claimed as a practical advantage over the grouped recipe; its value here is diagnostic. The per-channel interventions identify a sensitive map. Whether changing the rounding recipe for that map alone explains the grouped result remains open, because the grouped comparison also changes grid symmetry and every other tensor.

The initial early/late split scored 0 for C7E and 48 for C7L, but C7E contained 96\% of the elements. A finer partition does not support an early-block interpretation. Quantizing the three embedder tensors alone (E1) scored 0, whereas quantizing the 432 tensors in blocks 0--26 with embedders at bf16 (E2) scored 49. The four matched 7-block windows scored 50, 48, 50, and 50, so each tested block window scored at least 48/50 on seed~7. Within the embedder set, quantizing the two timestep tensors alone (T1, \texttt{t\_embedder.1.linear\_1/2}) scored 0 at both seeds. Quantizing the single remaining embedder tensor (X1, \texttt{x\_embedder}) scored 50 and 49. Splitting the two maps sharpens the attribution. Quantizing only \texttt{linear\_1} (T1A, one tensor, \texttt{t\_embedder.1.linear\_1.weight} $[2048,2048]$, mean absolute weight error 0.00024) scored 0/50 on the seed-7 panel with zero episode errors: against C0 it lost 49 episodes and gained none ($-98$pp, $[-99.6,-86.9]$, $p=3.6\times10^{-15}$), and it was episode-identical to T1 (50 episodes failing under both). Its gripper close fraction was 0.102, matching T1 (0.101) against C0 (0.575). Under the prespecified criterion (collapse at $\leq$5/50), \texttt{linear\_1} is individually sufficient for the W4 collapse at per-channel W4 on this panel. The complementary arms address both remaining questions on the seed-7 panel; a reference re-evaluation reproduced the C0 count (49/50, per-task 5$\times$9+4). Quantizing only \texttt{linear\_2} (T1B, one tensor) scored 50/50 with zero episode errors (against C0: 0 lost, 1 gained, $+2$pp, $[-5.3,+10.5]$, $p=1.0$; gripper close fraction 0.575, matching C0), meeting the prespecified not-sufficient criterion ($\geq$45/50). Of the two timestep maps tested individually on seed~7, sufficiency is therefore specific to \texttt{linear\_1} at per-channel W4 on this panel, despite \texttt{linear\_2} carrying the larger mean weight error. Protecting \texttt{linear\_1} alone (P1: W4 on all 453 other DiT linear weights, including \texttt{linear\_2}, the input embedder, and the terminal projection; protected tensor bitwise-verified) scored 48/50 (against C0: 2 lost, 1 gained, $-2$pp, $[-11.6,+7.1]$, $p=1.0$; gripper 0.567), meeting the prespecified rescue criterion ($\geq$45/50). The repair claim is thus map-level in the named all-but-\texttt{linear\_1} background, not only embedder-level; necessity in every treatment context is not claimed, and both complementary arms were evaluated on seed 7 only.

The pooled counts were 0/100 for T1, 99/100 for X1, and 98/100 for the 451-tensor rescue (R1), against 97/100 for C0. Relative to C0, T1 lost 97 episodes and gained none. R1 retained 96 of the 97 reference successes, lost one, and gained two. Its total of 98 therefore describes recovery with episode turnover and does not establish improvement over C0 (1 lost, 2 gained, $p=1.0$). Relative to C1, R1 gained 50 episodes and lost none at seed~7, and gained 48 and lost none at seed~8. These comparisons address distinct interventions with distinct effective weights: T1 (2 tensors) tests sufficiency at per-channel W4, E2 (432 tensors) tests the block complement, and C1 versus R1 tests protection of all three embedders inside the full scope. R1 is the complement of E1 within C1, rather than an independent replication of the T1 sufficiency test, so the localization does not double-count one intervention.

T1 contains 16,777,216 elements and X1 contains 147,456, so their contrast alone confounds tensor identity with quantization dose. T1A sharpens the dose comparison: \texttt{linear\_1} alone (4,194,304 elements) collapses the policy although its mean weight error (0.00024) is approximately one-quarter of \texttt{linear\_2}'s (0.00092, from the T1 quantization record)---the sufficient map carries the smaller perturbation. The E2 and R1 interventions bound that interpretation: each quantized approximately 1.9 billion elements while scoring 49 and 50, respectively, at seed~7, consistent with the four block-window results (each within one discordant episode of C0). No comparably large non-embedder scope reproduces the collapse. Copy-mean RMS was 0.516 for C1 and 0.507 for T1, compared with 0.0088 for C5, 0.044 for R1, and 0.017 for X1. Sampler-state replay in the C2 background (every eligible tensor except the terminal projection quantized) showed the full coherent shift present at the first denoiser call on shared C0 states, so multi-call feedback is not required to produce coherent error in that background; the quantized denoiser call itself produces it, and copy-averaging passes the coherent component through. This replay does not identify \texttt{linear\_1} as the source of the shift---the map attribution rests on the T1A/T1B/P1 interventions above, and replaying those arms on identical inputs remains future work. Sign convention: a gripper action above zero is the close command, and the replayed C2-minus-C0 gripper copy-mean shift was positive ($+0.97$ to $+1.03$ across calls), i.e.\ toward the close threshold on shared states; the closed-loop gripper-close fractions reported above are step-weighted over divergent trajectories and full failure horizons, so they are not directly comparable to the shared-state shift. Together, these measurements localize the tested Cosmos W4 failure to timestep conditioning, and within it to a single sufficient map: \texttt{linear\_1} alone reproduces the collapse at per-channel W4 on the seed-7 panel. Which timestep range or modulation path carries the effect remains open; \texttt{linear\_2} sufficiency (no) and protect-\texttt{linear\_1} rescue (yes, in the all-but-\texttt{linear\_1} background) are now measured on the seed-7 panel.

\section{Output-layer protection is configuration-dependent}

\subsection{OFT}

VLAQuantBench already demonstrated \texttt{fc2} protection at weight-only W3 on LIBERO-Long and under activation quantization across suites~\cite{vlaquantbench}. Here we measured paired protection effects on Spatial at per-channel W4 and selected W3 recipes, and compared grouping and grid symmetry with \texttt{fc2} held at bf16 (Figure~\ref{fig:protection}). On the OFT W4 panel, bf16 scored 50/50. Per-episode outcomes were recorded for the bf16 reference on the same seed-7 panel (50/50, zero episode errors, 5/5 on every task), so every contrast against bf16 below is an exact paired contrast. W4 on all tensors scored 8 (against bf16: 42 lost, 0 gained, $-84$pp, $[-91.7,-69.6]$, $p=4.5\times10^{-13}$), head-only W4 scored 14, backbone-only W4 scored 49 (against bf16: 1 lost, 0 gained, $-2$pp, $[-10.5,+5.3]$, $p=1.0$), and W8 scored 49. Restoring the 28,672 weights of \texttt{fc2} in the all-tensor W4 configuration (A1) raised success from 8 to 49, with 41 paired gains and no losses ($+82$ percentage points, interval $[67.3,89.7]$, $p=9.1\times10^{-13}$). A1 finished one episode below bf16 (1 lost, 0 gained, $-2$pp, $[-10.5,+5.3]$, $p=1.0$); its single failure is an episode that W4-all also failed, so all eight W4-all successes remained successful under A1. For \texttt{fc2}, median row-relative RTN error was 17.0\%, and 42.4\% of weights rounded to zero. Global relative errors were similar for \texttt{fc2} (18.9\%) and \texttt{fc1} (17.6\%), yet A1 recovered 49/50 with \texttt{fc1} still quantized, so global weight error alone does not explain the rescue obtained by protecting the direct action readout.

On LIBERO-10, bf16 scored 48, W4-all scored 2, and NF4 scored 46. Matching the NF4 tensor scope with round-to-nearest quantization (RTN, A2, 437 model linear tensors) scored 45. Scope therefore accounts for most of the observed gap on this panel, while smaller interactions with the quantization recipe remain possible. The matched comparison is ``no detectable difference'' ($-2$pp, $[-13.7,9.5]$, $p=1.0$), not a powered equivalence proof.

The W4 and head/backbone arms above use the full 450-tensor eligible scope; the W3 benchmark-scope arms below use a distinct 442-tensor list (441 quantized plus \texttt{fc2} when protected), and the two scopes should not be conflated. At per-channel W3 on the full eligible scope, restoring \texttt{fc2} left success at 0/50 in both conditions, with zero discordant episodes. The actions nevertheless changed, with mean summed absolute difference 0.153 across action dimensions, gripper-close fraction 1.0 in every episode of both arms, and all episodes running the full horizon. The correct statement is that restoration is \emph{insufficient for task success} at per-channel W3; the records cannot show the actions are identical, and the summaries show they are not. At group-128 W3, the all-quantized 442-tensor configuration (GA) scored 36 and the protected configuration (GP, 441 tensors) scored 50. Protection recovered exactly the 14 episodes GA lost relative to bf16 (GA against bf16: 14 lost, 0 gained, $-28$pp, $[-41.7,-15.3]$, $p=1.2\times10^{-4}$), with no paired losses ($+28$ points, interval $[+15.3,+41.7]$, Holm-adjusted $p=3.7\times10^{-4}$), and GP was episode-identical to bf16 (50/50, 0 lost, 0 gained, 0pp, $[-7.1,+7.1]$); the 441 shared quantized tensors were bitwise identical (SHA-256), so the contrast isolates \texttt{fc2} precision exactly. The protected per-channel benchmark configuration on the same 441-tensor list ($C_{\mathrm{GP}}$) scored 0 (against bf16: 50 lost, 0 gained, $-100$pp, $[-100,-89.9]$, $p=1.8\times10^{-15}$). This cross-recipe contrast ($+100$pp, exploratory) tests granularity and grid asymmetry together; the decoupling arms below separate them. The two protected cross-cells were evaluated on the same 441-tensor list: group-128 symmetric W3 with \texttt{fc2} protected (G128S-P) scored 46/50 (against bf16: 4 lost, 0 gained, $-8$pp, $[-18.8,+0.6]$, $p=0.125$), while per-channel asymmetric W3 with \texttt{fc2} protected (PCA-P) scored 1/50 (against bf16: 49 lost, 0 gained, $-98$pp, $[-99.6,-86.9]$, $p=3.6\times10^{-15}$; against G128S-P: $-90$pp, $[-95.1,-76.5]$, $p=5.7\times10^{-14}$; against the per-channel symmetric protected arm: $+2$pp, $p=1.0$). Under the prespecified criterion (one cross-cell $\geq$45/50, the other $\leq$5/50), granularity is the driver of the protected-recipe rescue: grouping without asymmetry recovers, asymmetry without grouping does not. Because matched unprotected cross-cells were not run, this identifies which protected recipes recover; it does not by itself establish which factor determines the benefit of \texttt{fc2} protection. As external context, VLAQuantBench reports 78\% for unprotected Spatial W3 group-128 asymmetric RTN over 200 episodes, compared with GA's 72\% (36/50) on this panel.

At W2, every tested scope scored 0: backbone (446 tensors), head (4), trunk-protected (3), model (444), and \texttt{fc2} alone (F, 1 tensor). Quantizing only \texttt{fc2} lost all 50 bf16 successes, establishing independent sufficiency for failure at per-channel W2 (ternary grid, this checkpoint and panel) and completing the sufficiency direction that the W4 rescue alone could not show. The common floor prevents a severity ranking across the W2 scopes, and W2 RTN is ternary, so W2 floors may partly reflect the ternary representation rather than width alone. The protection-rescue boundary for OFT lies between W4 (rescue) and per-channel W3 (no rescue), with grouped W3 rescuing again: protection value depends on the surrounding precision and recipe, not on the protected tensor alone.

\subsection{Native Octo}

Native Octo scored 35/50 in full precision, 0 with W4-all, 0 with head-only W4, and 33 with backbone-only W4 (Figure~\ref{fig:localization}, native Octo panel). Pooling Spatial seeds 7--9, Octo-Small falls from 95/150 to 0/150. In a 2,048-window screen (B1), restoring the 7,168 weights of \texttt{Dense\_1} removed 83\% of mean absolute action error, compared with 19\% for MLPResNetBlock\_2 (524,288 elements) and at most 5.5\% for the remaining blocks. The screen selected \texttt{Dense\_1}; held-out rollouts on the same suite and seed tested that selection. Restoration (B2) raised success from 0 to 23 ($+46$ points, $p=2.4\times10^{-7}$), still 12 episodes below full precision ($-24$ points, $[-38.7,-7.3]$, $p=0.012$). Quantizing only \texttt{Dense\_1} (B3) scored 0, and the random restoration control (7,168 random head elements) also scored 0.

The gripper-close fraction shifted from 0.54 to 0.05 under W4, but the gripper oracle (substituting the FP gripper dimension at each replan) recovered no successes. Open-loop diagnostics on 368 paired queries show systematic whole-vector bias (vertical translation $+0.458$, gripper $+0.443$; action MAE $5.9\times$ the diffusion resampling noise floor), so gripper non-closure is the most visible symptom of whole-vector bias at the output projection, not gripper-only error. \texttt{Dense\_1} alone was sufficient for collapse at per-channel W4 on this panel, while restoring it in the quantized head gave only partial recovery. Sufficiency and partial rescue are established in distinct treatment contexts; a comparative attribution (``dominant'') and strict necessity for every failure are not established; the residual deficit implicates the remaining quantized blocks, with MLPResNetBlock\_2 the next-ranked candidate.

\subsection{Retrained Octo heads}

Applying W4 output-layer protection (HP minus H) to retrained heads changed success by $+8$ points for diffusion (4 vs.\ 0), $+4$ for flow (31 vs.\ 29), and 0 for L1 (40 vs.\ 40), all nonsignificant after Holm adjustment over the 15 protection tests. The diffusion cliff remained at W4 in both scopes. Across the configurations tested in Figure~\ref{fig:protection}, protection recovered successes near the cliff for some architectures and recipes; it failed to move the retrained diffusion cliff or rescue per-channel W3 OFT. The native OFT rescue and the retrained-head null differ in head parameterization and training history; the transferable observation is qualitative (protection helps only near the cliff, and only in some architectures), not a magnitude that carries across checkpoints.

\section{Head recipes differ on a shared frozen backbone}

Octo provided the clean shared-backbone comparison among the models considered. OFT has a fused design, $\pi_{0.5}$ has an 18-layer expert, OpenVLA uses its language-model head to predict action tokens, and Cosmos lacks a separate action head. We froze the step-60,000 Octo backbone. We cached 52,970 windows from 432 episodes; after reserving 6,153 validation windows from held-out trajectories and excluding 1,146 padded-tail windows, we trained each head for 30,000 steps on the remaining 45,671 windows. Diffusion and flow each contained 1,697,792 eligible elements, and L1 contained 1,678,336 (1.15\% fewer). Inference used 20 diffusion steps, 10 Euler steps for flow, and one pass for L1. The comparison therefore estimates a recipe effect encompassing architecture, objective, learned weights, and inference together. A loss-specific reading (for example, L1 loss versus diffusion loss in isolation) exceeds the design.

\subsection{The full-precision gate changes the verdict}

At head-training seed~0, full-precision success counts were 37/50 for diffusion, 43/50 for flow, and 41/50 for L1. The 12-point spread exceeded the predeclared 10-point gate, despite $p=0.146$ for the flow--diffusion FP comparison. The seed-0 verdict under the contract is therefore \textsc{Unresolved} (Table~\ref{tab:glance}; Figure~\ref{fig:heads}). Head-only W4 scored 0, 29, and 40, respectively, giving full-precision-to-W4 losses of 74, 28, and 2 points. The excess loss for diffusion was 72 points relative to L1 (interval $[56,88]$) and 46 relative to flow ($[28,64]$; task-cluster $[24,68]$). Stratified random-subset backbone controls matched to the head element count solved 40, 39, and 41 episodes (head-minus-control separation 80pp, $[69.3,89.3]$), and backbone-only W4 with the diffusion head at FP retained 34/50. The W4 contrasts remain descriptive under the failed gate, because diffusion's lower starting success limited its possible absolute loss.

At diffusion training seed~1, prespecified before training, full precision scored 41 and head-only W4 scored 15. The paired loss was 52 points, with 28 episodes lost and two gained ($p=8.7\times10^{-7}$). The full-precision spread in this comparison was 4 points, which passed the gate and yielded the conditional \textsc{Establish} verdict under the original rule: the seed-1 loss exceeds L1's by 50pp ($[28,70]$) and flow's by 24pp ($[2,44]$), with subset controls at 41/42/42. The direction of diffusion sensitivity persisted, but its severity depended on training seed: the W4 loss was 74 points at seed~0 and 52 at seed~1 (contrast 22pp, $[6,40]$). Only diffusion was retrained at a second seed, so flow and L1 severity across training seeds remains unmeasured. A validation-matched sensitivity analysis (L1 at its step-5000 best-validation checkpoint, 42 to 38, degradation 8pp) leaves the ordering unchanged.

\subsection{Point cliffs and interval-supported crossings}

At seed~0, across head-only W6, W5, W4, W3, and W2, diffusion scored $41,44,0,0,0$; flow scored $44,39,29,16,0$; and L1 scored $44,41,40,0,0$ (Figure~\ref{fig:heads}A). The prespecified cliff criterion combined a loss of at least 20 percentage points with interval support: a crossing requires the Bonferroni-adjusted lower bound to reach 20 percentage points, an interval spanning 20 points is inconclusive (unresolved), and retention requires the adjusted upper bound below 20 points. Diffusion met the criterion at W4 (loss $+74$pp, Bonferroni interval $[46.3,88.3]$, discordants 37/0). Flow's W4 point loss was 28 points (16/2), but its Bonferroni interval $[3.3,49.2]$ straddled the threshold, so flow is \emph{unresolved} at W4; its first supported crossing was W3 ($[27.9,70.3]$). L1 was also unresolved at W4 ($+2$pp, 7/6) and crossed at W3 ($[54.7,93.2]$). An unresolved comparison does not certify preservation of performance.

Point-estimate cliffs (first width with at least 20pp paired loss versus own FP) were W4 for diffusion, W4 for flow, and W3 for L1. No interval-compatible triple satisfies the strict ordering diffusion $>$ flow $>$ L1, so the strict ordering is falsified under the prespecified classification. The shared W4 point-cliff location for diffusion and flow masks a substantial paired difference in outcomes: diffusion scored 0, flow scored 29, and all 29 flow successes were flow-only discordants. ``Flow ties diffusion at W4'' is therefore true only of point-estimate labels, not as an inferential claim. The defensible statement is: diffusion crosses at W4, flow is unresolved at W4 and crosses at W3, and L1 crosses at W3, with L1 breaking last in the weaker point-estimate sense. The retrained diffusion gripper-close fraction moved from 0.538 to 0.466 at W4-head, with no gripper lock, so catastrophic failure is not always gripper-lock. L1 at W3 showed a different failure, with the gripper locked closed (close fraction 0.9993). Flow degrades gradually across FP, W6, W5, W4, W3, and W2 (43, 44, 39, 29, 16, 0), while L1 holds through W4 and then collapses. On LIBERO-10, Spatial-trained heads scored 10, 18, and 5 at FP and fell to 0, 7, and 3 at head-only W4. These floor-limited results did not meet the two-suite evidence requirement, and the head swap is claimed for Spatial on this checkpoint only.

\section{Grouping and calibration recover W3 performance}

With the backbone in full precision, the retrained L1 head scored 41/50 in full precision and 0/50 with per-channel W3. Group-128 W3 RTN recovered 18 successes in a first evaluation and 17 in a repeat evaluation (Table~\ref{tab:recovery}). The recovery criteria, specified before the PTQ control result was evaluated, required at least 35 successes and a net gain of at least five episodes over the g128 PTQ control. Grouping alone fell short of the absolute gate. Both GPTQ calibration draws and both quantization-aware training (QAT) runs passed the gates.

\begin{table}[htbp]
\centering
\caption{Recovery at W3 in the tested Octo L1 head (head-only quantization, backbone at FP; 50 paired Spatial episodes, seed 7). Paired contrasts use the 17-success g128 RTN repeat evaluation. GPTQ and QAT are reported alongside each other without ranking.}
\label{tab:recovery}
\small
\setlength{\tabcolsep}{4pt}
\begin{tabular}{@{}p{3.4cm}p{2.2cm}p{5.6cm}p{3.4cm}@{}}
\toprule
Condition & Success & Paired vs.\ control / FP & Configuration \\
\midrule
FP (L1 seed 0) & 41/50 & --- & --- \\
Per-channel RTN W3 & 0/50 & --- & --- \\
g128 RTN W3 (PTQ) & 17/50 (18 in first evaluation) & FP$-$PTQ $+48$pp $[+29.2,+62.2]$ & --- \\
GPTQ g128 W3, draw 1 (seed 1234) & 43/50 & vs.\ PTQ 28 gained / 2 lost, $p=8.7\times10^{-7}$; retains 39/41 FP & 8,192 calibration windows, no retraining \\
GPTQ g128 W3, draw 2 (seed 2026) & 42/50 & vs.\ PTQ 27 gained / 2 lost, $p=1.6\times10^{-6}$; retains 38/41 FP & Same recipe, new draw \\
QAT g128 W3, seed 0 & 39/50 & vs.\ PTQ 24 gained / 2 lost, $p=1.05\times10^{-5}$; 12 outcome changes vs.\ FP & 30k-step retrain (STE) \\
QAT g128 W3, seed 1 & 43/50 & vs.\ PTQ (seed-0 control) 27 gained / 1 lost, $p=2.2\times10^{-7}$ & Retrain; FP comparison unmatched-seed \\
\bottomrule
\end{tabular}
\end{table}

GPTQ used sequential layer-wise calibration on 8,192 cached feature windows with 1\% damping, reducing per-layer output mean squared error to approximately half that of RTN (Appendix~E gives the full recipe, including static group scales from the original weights, natural column order without activation ordering, and the calibration-draw procedure). The two draws scored 43/50 and 42/50. Relative to the 17-success RTN control, the 43-success GPTQ draw gained 28 paired episodes and lost two ($p=8.7\times10^{-7}$). The draws retained 39 and 38 of the 41 full-precision successes, respectively. Their net differences from full precision were $+4$ points (interval $[-6.2,+14.6]$) and $+2$ points ($[-9.0,+13.1]$). The draws disagreed on seven episodes. Both cleared the recovery gates, but the intervals exceed any $\pm$5--10pp equivalence margin, so the claim is success totals near the FP reference on this panel (the two draws one episode apart, respectively two and one successes above the FP total, each retaining at least 38/41 FP successes), not demonstrated equivalence, not a repeatability estimate (which would require a repeatability reference beyond a single FP tally), and not superiority.

QAT used an identity straight-through estimator (quantized weights in the forward pass, gradients passed through unchanged) with FP master weights for 30,000 steps, matched to the head-training protocol (Appendix~E), and scored 39/50 at seed~0 and 43/50 at seed~1. Against full precision, seed-0 QAT changed the success outcome on 12 episodes (7 lost, 5 gained), compared with six and seven for the two GPTQ draws, consistent with retraining moving the decision boundary while calibration-aware rounding stays closer to the FP episode set. The seed-1 QAT result used an unmatched training seed, so its comparison to the seed-0 FP reference is not seed-matched. The GPTQ--QAT comparison did not establish a ranking ($p=0.344$), and the W4 QAT comparison was ceiling-limited (W4 head-only already scores 40/50). Within the tested head-only scope, recovery across calibration draws and QAT runs identifies the L1 per-channel W3 cliff as a recipe cliff, not an intrinsic head-capacity cliff: the same head, rounded or trained under g128, operates at W3 without the per-channel collapse. Both GPTQ draws and both QAT runs passed the recovery gates.

\begin{figure}[htbp]
\centering
\includegraphics[width=\textwidth]{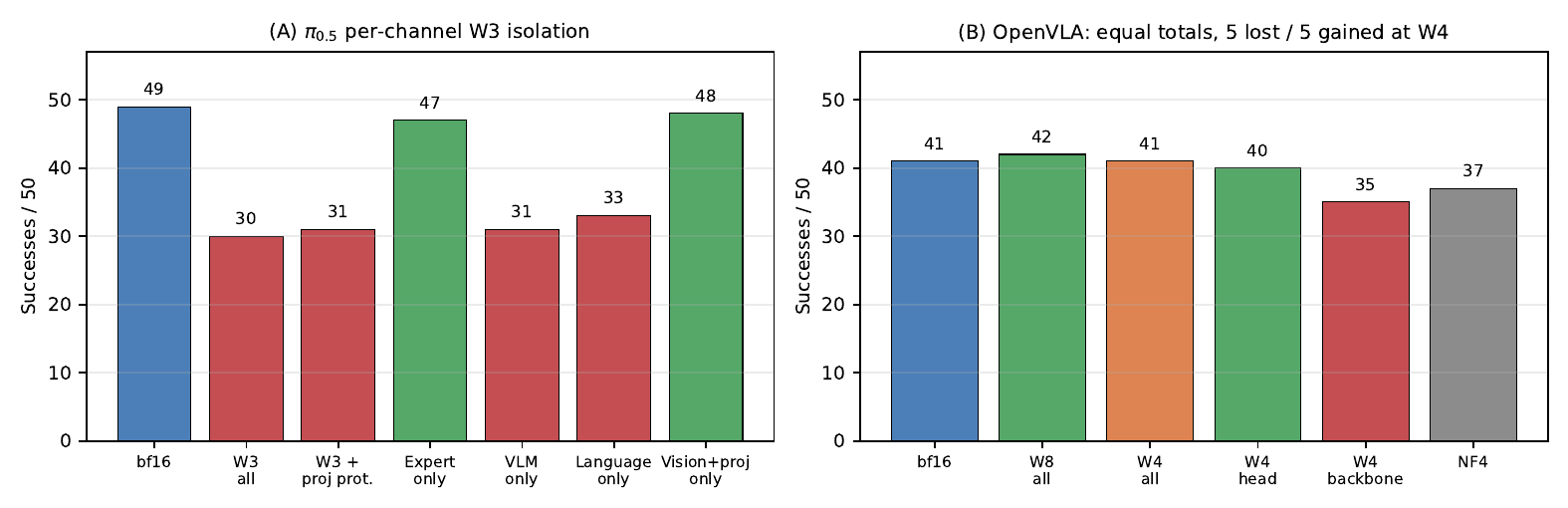}
\caption{Bounding results. (A) $\pi_{0.5}$ per-channel W3 isolation: expert-only quantization retains near-reference success, while VLM-only and language-only quantization reproduce the deficit; vision+projector quantization is near reference. (B) OpenVLA success totals: W4-all matches bf16 (41/50) while flipping 10 episode outcomes (5 lost, 5 gained).}
\label{fig:bounding}
\end{figure}

\section{Bounding results: $\pi_{0.5}$ and OpenVLA}
\label{sec:bounding}

On the 50-episode panel, $\pi_{0.5}$ succeeded on 49 episodes at bf16, 50 at W8, and 49 at W4 (Figure~\ref{fig:bounding}). At W4, 48 episodes succeeded under both precisions, one succeeded only at bf16, one succeeded only at W4, and none failed under both. Reducing the step count did not expose a W4 penalty. At 10, 5, and 2 flow steps, W4 succeeded on 49, 50, and 49 episodes, respectively, matching bf16 at each count (denoise-call counter verified). The observed quantization-by-step interaction was zero percentage points. This ablation provides no support for the step-count version of the step-averaging hypothesis, although probe action error grows as steps shrink (MAE 0.0115 to 0.0214) without failures.

At W3, quantizing all 456 linear layers reduced success to $30/50$. Isolating the 167 expert linears yielded $47/50$, with three losses and one gain relative to bf16 ($p=0.625$). Isolating the 289 vision--language model (VLM) linears yielded $31/50$, with 18 losses and no gains ($p=7.6\times10^{-6}$), compared with 30/50 for all-W3. Within the VLM, quantizing the 126 language linears yielded $33/50$ (16 losses, no gains, $p=3.1\times10^{-5}$), while quantizing the 163 vision and projector linears yielded $48/50$ (two losses, one gain, $p=1.0$). The language-only condition reproduced 13 of the 18 VLM losses and introduced three losses of its own (task--initialization pairs (2,2), (2,3), and (7,0)). The five losses unique to the full VLM condition included the task--initialization pair $(1,1)$ and all four task-6 losses, episodes that survive language-only and vision+projector-only quantization separately and therefore require the joint VLM scope. Language-only quantization lost all five bf16 successes on task~4 and all four on task~9, while tasks 0, 3, 5, and 8 lost none under any W3 scope. Task-clustered intervals were roughly twice as wide as episode-level intervals (for example, VLM-only loss $+36$pp, Newcombe $[+22.5,+49.6]$, cluster $[+10,+62]$). The supported statement is that W3 damage enters mainly through the language-model prefix, upstream of the action expert; full apportionment to language alone overstates the evidence.

Protecting the action projection (\texttt{action\_out\_proj}) at W3 raised success from $30/50$ to $31/50$. Nine paired outcomes changed, with five gains and four losses under protection. The protected-minus-all contrast was $+2$~pp in success terms (all-minus-protected $-2$~pp, interval $[-13.4,+9.5]$~pp). Protection thus changed individual outcomes despite its near-zero net effect: a null aggregate rescue, not no effect. The isolation results explain the small aggregate benefit: protecting the projection leaves the upstream language prefix exposed. At W2, the all-layer and protected conditions both scored $0/50$, with a gripper-lock signature (close fraction 0.052 vs.\ 0.573 at bf16). Expert-only W3 equivalence to bf16 is not established ($+4$pp loss, $[-5.5,+14.4]$); the expert result is ``no material loss detected on this panel,'' with its three losses concentrated on task~4.

The W3 result leaves a cross-stack discrepancy. VLAQuantBench reported $0/200$ for per-channel W3 $\pi_{0.5}$, compared with $30/50$ here. A grid-and-scope audit found that, given identical weights, the two quantization grids produce identical dequantized tensors (the $-4$ level is unoccupied at W3 by construction), and the scopes agree exactly at 456 linears and $2{,}825{,}220{,}096$ parameters. In a cadence bridge toward the comparison protocol, executing 10 actions per replan ($r10$) yielded $49/50$ at bf16 and $29/50$ at W3, compared with $30/50$ at W3 for $r5$ (discordants 3/2, $p=1.0$). Changing cadence therefore did not reproduce the collapse on our stack, excluding cadence as the explanation in that check. Checkpoint provenance (LeRobot v044 versus openpi), MuJoCo version (3.3.2 versus 2.3.7), and panel size (200 versus 50 episodes, inits 0--19 versus 0--4) remain unresolved differences. We retain the gap as an unresolved reproducibility observation and scope our $\pi_{0.5}$ claims to the openpi checkpoint, replan-5 (with the $r10$ bridge), MuJoCo 2.3.7 configuration tested here.

OpenVLA scored $41/50$ at bf16, $42/50$ at W8, $41/50$ at W4-all, $40/50$ at head-only W4 (LM head, 1 tensor), $35/50$ at backbone-only W4, and $37/50$ at NF4. For bf16 and W4-all, 36 episodes succeeded under both, five succeeded only at bf16, five succeeded only at W4-all, and four failed under both. The paired difference was 0~pp (interval $[-12.8,+12.8]$~pp, $p=1.0$, task-clustered interval $[-10,+12]$~pp). Equal totals concealed $20\%$ episode turnover, with losses concentrated on task~4 and gains scattered. The correct statement is ``no net change detected with 20\% episode turnover,'' not that W4 is lossless; the interval excludes neither a 12pp loss nor a 12pp gain. In the exploratory backbone-only versus all-layer comparison, seven discordant episodes favored W4-all and one favored backbone-only W4 ($p=0.070$), opposite to a monotone scope story; we treat it as exploratory.

Corrected teacher-forced replay on 30 initial observations (tasks 0--9, inits 0--2) found a step-zero action-token flip rate of $71.0\%$, a mean bin displacement of 22.3 on a 256-bin scale, and a gripper flip rate of $63.3\%$ against a $2.9\%$ bf16 teacher-forcing sanity baseline (generate-versus-forward numerics). Extending the same records locates the flips: every one of the 30 observations has at least one teacher-forced flip (three flip all seven action dimensions); per-dimension flip rates are $x$ 0.800, $y$ 0.833, $z$ 0.667, roll 0.600, pitch 0.633, yaw 0.800, gripper 0.633; and conditioning on the bf16 top-2 margin, flip rates are 0.886 $[0.829,0.944]$ in the lowest-margin tercile, 0.786 $[0.651,0.895]$ in the middle tercile, and 0.457 $[0.391,0.522]$ in the highest-margin tercile (task-cluster bootstrap). The gripper dimension is not special at step zero (flip 0.633 versus 0.722 for arm dimensions; mean absolute bin displacement 22.7 versus 22.2). Among 21 linked episodes that retained success, mean displacement was 21.4 bins and the gripper flipped in 13. Mean displacement was 17.9 bins for the two covered losses and 34.2 for the three covered gains. Step-zero displacement did not separate retained successes from losses in this subset, and gained episodes displaced most. Replay rules out unchanged-argmax absorption at these observations, and the margin conditioning shows that flips were more frequent in the lowest-margin tercile but remained common in the highest-margin tercile: nearly half of the highest-margin positions flip, and flips occur in every observation and every action dimension. Large decoded displacements at the first action, including gripper flips in retained episodes, are compatible with eventual success. What it cannot do is identify why retained episodes survive (replanning correction, task tolerance, or later-step token behavior), because only step-zero observations were replayed and the covered lost cell has $n=2$; a true multi-step trajectory replay requires additional rollouts and has not been run. The closed-loop tolerance mechanism remains unidentified. An earlier replay implementation reported 67.6\%; it excluded 64 valid action ids through a padded-vocabulary range error and is not used here.

The Octo-Base checkpoint control bounds family-level readings. On LIBERO-Spatial, reference precision, W4-all, and head-only W4 scored 37, 41, and 43 successes out of 50. On LIBERO-10, reference precision scored 20 and W4-all scored 18. The checkpoints compared for scale also differed in training duration (190k versus 60k steps), limiting the inference to checkpoint robustness rather than scale causality. Of the predeclared pairwise criteria (at least 5pp degradation difference, interval excluding zero, on each of two suites), Octo--$\pi_{0.5}$ met its criteria ($+70$pp Spatial, $+42$pp LIBERO-10), as did OFT--$\pi_{0.5}$ ($+84$pp, $+92$pp). Octo--OFT did not meet its criteria (Spatial interval includes zero; the LIBERO-10 gap is floor-driven by Octo-Small's 42\% FP baseline). Head-localized failure is therefore established inside the tested Octo-Small and OFT configurations, with cross-policy sensitivity described as model/checkpoint/recipe-associated except where the head-swap design licenses the stronger conditional claim.

\section{What predicts sensitivity?}

For an input activation $x$, a weight perturbation $\Delta W$, and the local Jacobian $J$ from layer output to decoded action, the first-order action perturbation is
\[
    \delta a \approx J\,\Delta W\,x .
\]
A weight-only statistic omits which directions the activations occupy, how the quantization error aligns with those directions, and how the downstream map transforms the resulting perturbation. When a perturbed signal is reused, its first-order contributions sum. Their alignment determines whether they reinforce or cancel. This motivates a sharper hypothesis: at comparable local activation error, action error depends on directional gain and reuse of the perturbed signal. Depth above a projection could moderate that gain, but depth alone gives no guaranteed sign. The hypothesis is consistent with the pattern of results without being tested by them: Cosmos timestep conditioning is a reused signal whose perturbation reaches every denoising call; OFT's \texttt{fc2} writes directly to action coordinates with no downstream layer to absorb bias; $\pi_{0.5}$'s language prefix is reused as conditioning for the expert, consistent with the small aggregate benefit of protecting the expert's output projection in the tested W3 configuration.

The exploratory geometry screen illustrates the difficulty of ranking sites from per-tensor statistics. In Cosmos, the final projection had the worst measured geometry yet was harmless when quantized alone (50/50), while the moderately ranked \texttt{t\_embedder} was fatal. In $\pi_{0.5}$, vision weights had worse geometry than language weights, yet language quantization accounted for most VLM losses. The screen lacks a common position variable across architectures, a balanced sample of sites, and a held-out ranking. It establishes no general law relating position to sensitivity, and we report it as a negative screen plus a hypothesis, not as evidence that position dominates geometry. Judged against these cases, bit width, grouping, and scope show the clearest conditioning effects (OFT W4 $8\to49$, g128 W3 $36\to50$, per-channel W3 $0\to0$). A dedicated head does not predict rescue ($\pi_{0.5}$ has one, with a null aggregate rescue). Output target alone does not sort the cases (direct-action OFT and diffusion Octo both rescue in some configurations; flow $\pi_{0.5}$ does not). Iterative feedback is neither necessary (OFT) nor sufficient ($\pi_{0.5}$ step ablation). Training provenance does not classify (rescues in from-scratch Octo and VLM-pretrained OFT; OFT and $\pi_{0.5}$ differ despite both being VLM-based). Depth above the projection remains the leading untested candidate.

GPTQ embodies one part of the directional account by using calibration activations to allocate weight error where its estimated cost to layer outputs is lower, which is why equal weight errors have unequal functional cost and why GPTQ recovers W3 performance that plain rounding cannot. For diffusion policies, timestep-conditioned measurements could test how that cost varies across uses of the same weights. Teacher-forced replay measures local changes under fixed observations, while paired closed-loop episodes establish whether those changes accompany gains or losses in task success. The two measurements answer different questions, and the OpenVLA linkage shows they need not agree at step zero.

\section{Limitations}

The comparisons concern individual checkpoints, suites, and 50-episode panels, with two disjoint panels for Cosmos. Task concentration limits episode-level inference, which is why task-cluster intervals are reported for selected contrasts. At the floor, even $0/50$ has a Wilson upper bound of $7.1\%$, and secondary effects can be hidden; LIBERO-10 head transfer is particularly floor-limited. The Cosmos single-map and protect-\texttt{linear\_1} results (T1A, T1B, P1) and the OFT decoupling cross-cells rest on the seed-7 panel only, without seed-8 replication. Single-seed panels (seed 7) support most contrasts; Cosmos embedder arms and OFT/Octo native W4 arms have seed replication, but head bit-width cells do not.

Generalizing any sufficiency or rescue statement beyond its tested configuration requires new evidence of specific kinds, none of which the present panels supply: the same only/protect pair at adjacent bit widths (the Cosmos cliff is bracketed at W5/W4, but T1 sufficiency is tested only at W4); the same pair under further grid families (granularity versus asymmetry is now separated for the protected OFT W3 recipes, but not for unprotected scopes or other policies); the same pair with activation quantization enabled (W4A4/W4A8), since activation error can move the dominant locus; and replication on a second checkpoint and a perturbed panel. Until those cells exist, statements of the form ``module $M$ causes the failure'' should be read with their indices attached. All evaluations used simulation; the primary sensitivity arms used weight-only fake quantization, with deployable-recipe arms (NF4, torchao) included only as scope context. Activation quantization, packed kernels, timing, energy, memory in deployment, and real-robot behavior were outside the measurements. Their memory figures do not transfer to fake-quantized arms. At W2, bit width is confounded with the ternary representation. Granularity and grid asymmetry remain entangled in the original g128 contrasts outside the protected-OFT decoupling cells.

The Octo head swap measures the effect of a recipe bundle conditional on a co-adapted, frozen backbone (the backbone was originally fine-tuned with a diffusion head). Only the diffusion condition was replicated across training seeds, and severity varied by 22pp between seeds. The B1 screen reused the same suite and seed as its rollout confirmation. QAT seed~1 lacked a seed-matched FP comparison. OpenVLA margin replay covered only step zero and initializations 0--2, including just two linked losses. The cross-stack $\pi_{0.5}$ W3 discrepancy remains open. Discovery-versus-confirmation discipline is imperfect by construction in a study that localizes failures adaptively: screens nominate sites, and narrower interventions test them, but the screen denominator and random-control matching bound how strongly the nominated site can be called the unique cause. Where a floor or ceiling saturates (W2 scopes, W4 QAT), interactions are unresolved rather than absent.

\section{Conclusion and next experiments}

Four scoped claims delimit the present evidence. First, the timestep-conditioning module localizes the Cosmos per-channel W4 failure, and a single map within it is sufficient: quantizing only its two linear maps loses all 97 bf16 successes across two panels, quantizing only \texttt{linear\_1} loses all 49 seed-7 reference successes (0/50, episode-identical to the two-map arm), quantizing only \texttt{linear\_2} loses none (50/50), protecting \texttt{linear\_1} alone in the all-but-\texttt{linear\_1} background restores 48/50, and restoring only the three embedder tensors recovers 96 of the 97 pooled reference successes, while the terminal projection is neither sufficient nor necessary for failure in this checkpoint and recipe. Second, output-layer protection benefit is configuration-dependent: OFT \texttt{fc2} restoration is a one-directional pure rescue at W4 (41 gained, 0 lost) and at group-128 W3 (14/0), insufficient at per-channel W3 (with \texttt{fc2} protected, both group-128 W3 recipes recovered---46/50 symmetric, 50/50 asymmetric---and neither per-channel recipe did---0/50, 1/50; matched unprotected cross-cells were not evaluated), and at per-channel W2 quantizing only \texttt{fc2} yielded 0/50 against 50/50 at bf16; native Octo \texttt{Dense\_1} restoration is a partial rescue (23/50 vs.\ FP 35/50); retrained-head protection moves no cliff. Third, head recipes differ in low-precision performance on the shared frozen Octo backbone (W4 head-only 0/29/40 for diffusion/flow/L1 at seed 0), with the seed-0 gate failure reported, a conditional \textsc{Establish} verdict from the prespecified seed-1 replication, and no universal ordering: diffusion crosses at W4, flow is unresolved at W4 and crosses at W3, and L1 crosses at W3. Fourth, grouping and calibration recover substantial W3 performance in the tested Octo L1 head (per-channel 0, g128 RTN 17, GPTQ 43/42 across two draws, QAT 39/43, FP 41), with GPTQ/QAT totals near the FP reference rather than demonstrated equivalence, and GPTQ/QAT unranked. Bounding results narrow two tempting simplifications: $\pi_{0.5}$ W3 damage enters mainly through the language prefix (13/18 shared losses), and the tested output-protection arm gave only a null aggregate rescue; OpenVLA's equal W4 total conceals 20\% episode turnover with frequent step-zero token flips, so aggregate robustness is not losslessness.

The next experiments, in priority order, are:

\begin{enumerate}
    \item \textbf{Projection-depth causal test.} On the frozen Octo backbone, cross two head recipes with shallow versus deeper downstream depth after a probe projection ($2\times2$), holding projection dimensions, quantizer, and capacity matched. Prespecify the FP gate and a pilot bit width off floor and ceiling. The primary contrast is the within-recipe change in the projection-quantization penalty as depth changes; measure perturbation immediately after the projection and at the decoded action. A well-powered null would constrain the proposed role of depth and is itself valuable.
    \item \textbf{Replicate the map split and decoupling cells.} T1B (\texttt{linear\_2} not sufficient, 50/50), P1 (protect-\texttt{linear\_1} rescue, 48/50), and the OFT decoupling cross-cells were evaluated on seed 7. Replicate them on the disjoint seed-8 panel and add the matched unprotected OFT cross-cells; the unprotected cells would test whether grouping also changes the incremental benefit of protection.
    \item \textbf{Prospective prediction.} Commit, before evaluation, a measurable error-propagation property that selects the vulnerable site or repair on a held-out checkpoint, and test whether it beats the protect-the-projection baseline. Retrospective localization, however clean, does not yet predict.
    \item \textbf{Real-robot validation.} Test whether the localized sites and conditional rescues survive contact dynamics, latency, and observation noise. No simulation result in this manuscript licenses a deployment claim.
    \item \textbf{Second-backbone replication.} Replicate the head-recipe comparison on one additional backbone only after the depth test, rather than repeating uncontrolled head substitutions on every policy. A controlled depth intervention would clarify whether a second-backbone comparison tests the same mechanism.
    \item \textbf{Fault-guided training test.} Test whether a specific, verified internal fault predicts which correction a policy will lose, and whether fault-guided example selection retains that correction better than SQIL-style saliency weighting or untargeted scene-shift augmentation at the same labeled data budget, holding out both scene shifts and quantization settings; if ordinary teacher matching plus augmentation ties it, the training method should be dropped and only the causal result kept.
\end{enumerate}

\paragraph{Data and code availability.} The per-episode outcomes, evaluation seeds, tensor-scope definitions, and analysis scripts underlying the reported numbers are available from the corresponding author on request. Appendix~F summarizes record coverage and its limitations.

\paragraph{Acknowledgments and AI-use disclosure.} AI assistants (Muse and OpenAI Codex models used for review) assisted with experiment execution under the first author's direction, analysis, and manuscript preparation. The authors verified the final text, citations, and numerical results and take responsibility for the content.

\bibliographystyle{plainnat}
\bibliography{refs}

@inproceedings{openvla,
  title={{OpenVLA: An Open-Source Vision-Language-Action Model}},
  author={Kim, Moo Jin and Pertsch, Karl and Karamcheti, Siddharth and Xiao, Ted and Balakrishna, Ashwin and Nair, Suraj and Rafailov, Rafael and Foster, Ethan and Lam, Grace and Sanketi, Pannag and others},
  booktitle={Conference on Robot Learning (CoRL)},
  year={2024}
}

@article{oft,
  title={{Fine-Tuning Vision-Language-Action Models: Optimizing Speed and Success}},
  author={Kim, Moo Jin and Finn, Chelsea and Liang, Percy},
  journal={arXiv preprint arXiv:2502.19645},
  year={2025}
}

@inproceedings{octo,
  author = {Dibya Ghosh and Homer Rich Walke and Karl Pertsch and Kevin Black and Oier Mees and Sudeep Dasari and Joey Hejna and Tobias Kreiman and Charles Xu and Jianlan Luo and You Liang Tan and Lawrence Yunliang Chen and Quan Vuong and Ted Xiao and Pannag R. Sanketi and Dorsa Sadigh and Chelsea Finn and Sergey Levine},
  title={{{Octo}: An Open-Source Generalist Robot Policy}},
  booktitle = {Robotics: Science and Systems XX},
  year = {2024},
  url = {https://www.roboticsproceedings.org/rss20/p090.html}
}

@article{pi05,
  author = {{Physical Intelligence} and Kevin Black and Noah Brown and James Darpinian and Karan Dhabalia and Danny Driess and Adnan Esmail and Michael Equi and Chelsea Finn and Niccolo Fusai and Manuel Y. Galliker and Dibya Ghosh and Lachy Groom and Karol Hausman and Brian Ichter and Szymon Jakubczak and Tim Jones and Liyiming Ke and Devin LeBlanc and Sergey Levine and Adrian Li-Bell and Mohith Mothukuri and Suraj Nair and Karl Pertsch and Allen Z. Ren and Lucy Xiaoyang Shi and Laura Smith and Jost Tobias Springenberg and Kyle Stachowicz and James Tanner and Quan Vuong and Homer Walke and Anna Walling and Haohuan Wang and Lili Yu and Ury Zhilinsky},
  title={{{$\pi_{0.5}$}: A Vision-Language-Action Model with Open-World Generalization}},
  journal = {arXiv preprint arXiv:2504.16054},
  year = {2025}
}

@inproceedings{libero,
  title={{LIBERO: Benchmarking Knowledge Transfer for Lifelong Robot Learning}},
  author={Liu, Bo and Zhu, Yifeng and Gao, Chongkai and Feng, Yihao and Liu, Qiang and Zhu, Yuke and Stone, Peter},
  booktitle={Advances in Neural Information Processing Systems (NeurIPS)},
  year={2023}
}

@inproceedings{gptq,
  title={{GPTQ: Accurate Post-Training Quantization for Generative Pre-trained Transformers}},
  author={Frantar, Elias and Ashkboos, Saleh and Hoefler, Torsten and Alistarh, Dan},
  booktitle={International Conference on Learning Representations (ICLR)},
  year={2023}
}

@inproceedings{awq,
  title={{AWQ: Activation-aware Weight Quantization for LLM Compression and Acceleration}},
  author={Lin, Ji and Tang, Jiaming and Tang, Haotian and Yang, Shang and Chen, Wei-Ming and Wang, Wei-Chen and Xiao, Guangxuan and Dang, Xingyu and Gan, Chuang and Han, Song},
  booktitle={Conference on Machine Learning and Systems (MLSys)},
  year={2024}
}

@inproceedings{smoothquant,
  title={{SmoothQuant: Accurate and Efficient Post-Training Quantization for Large Language Models}},
  author={Xiao, Guangxuan and Lin, Ji and Seznec, Mickael and Wu, Hao and Demouth, Julien and Han, Song},
  booktitle={International Conference on Machine Learning (ICML)},
  year={2023}
}

@inproceedings{bnb,
  title={{QLoRA: Efficient Finetuning of Quantized LLMs}},
  author={Dettmers, Tim and Pagnoni, Artidoro and Holtzman, Ari and Zettlemoyer, Luke},
  booktitle={Advances in Neural Information Processing Systems (NeurIPS)},
  year={2023}
}

@article{qvla,
  title={{QVLA: Not All Channels Are Equal in Vision-Language-Action Model's Quantization}},
  author={Xu, Yuhao and Yang, Yantai and Fan, Zhenyang and Liu, Yufan and Li, Yuming and Li, Bing and Zhang, Zhipeng},
  journal={arXiv preprint arXiv:2602.03782},
  year={2026}
}

@article{omegaqvla,
  author = {Xinyu Wang and Mingze Li and Sicheng Lyu and Dongxiu Liu and Kaicheng Yang and Ziyu Zhao and Yufei Cui and Xiao-Wen Chang and Peng Lu},
  title={{{$\Omega$-QVLA}: Robust Quantization for Vision-Language-Action Models via Composite Rotation and Per-step Scaling}},
  journal = {arXiv preprint arXiv:2605.28803v1},
  year = {2026}
}

@article{mixqvla,
  title={{Mix-QVLA: Task-Evidence-Aware Mixed-Precision Quantization of Vision-Language-Action Models}},
  author={Ranjan, Navin and Savakis, Andreas},
  journal={arXiv preprint arXiv:2606.19565},
  year={2026}
}

@article{agq,
  title={{AGQ: Action-Guided Ultra-Low-Bit Quantization for Vision-Language-Action Models}},
  author={Qiu, Xuhong and Wu, Zhuoyu and Zheng, Qiawei and Ou, Wenhui and Fang, Wenqi and Phan, Rapha{\"e}l C.-W.},
  journal={arXiv preprint arXiv:2610.33074},
  year={2026}
}

@article{vlaquantbench,
  title={{VLAQuantBench: Closed-Loop Evaluation of Post-Training Quantization for Vision-Language-Action Models}},
  author={Xu, Jiuyi and Jin, Qing and Chen, Meida and Wang, Song and Sui, Yang and Shi, Yangming},
  journal={arXiv preprint arXiv:2609.25376},
  year={2026}
}

@article{loopq,
  title={{LoopQ: Fair, Closed-Loop Evaluation of Quantized Vision-Language-Action Models}},
  author={Bukhari, Syed Umer and Almgren, Magnus and Ali-Eldin, Ahmed},
  journal={arXiv preprint arXiv:2611.05093},
  year={2026}
}

@article{cosmos,
  title={{Cosmos Policy: Fine-Tuning Video Models for Visuomotor Control and Planning}},
  author={Kim, Moo Jin and Gao, Yihuai and Lin, Tsung-Yi and Lin, Yen-Chen and Ge, Yunhao and Lam, Grace and Liang, Percy and Song, Shuran and Liu, Ming-Yu and Finn, Chelsea and Gu, Jinwei},
  journal={arXiv preprint arXiv:2601.16163},
  year={2026}
}

@article{quantvla,
  title={{QuantVLA: Scale-Calibrated Post-Training Quantization for Vision-Language-Action Models}},
  author={Zhang, Jingxuan and Hsieh, Yunta and Wan, Zhongwei and Lin, Haokun and Wang, Xin and Wang, Ziqi and Lei, Yingtie and Zhang, Mi},
  journal={arXiv preprint arXiv:2602.20309},
  year={2026}
}

@article{sacq,
  title={{SACQ: Structure-Aware Codebook Quantization for Ultra-Low-Bit Vision-Language-Action Models}},
  author={Lee, Haesung and Han, Insu},
  journal={arXiv preprint arXiv:2610.41408},
  year={2026}
}

@article{qwam,
  title={{Q-WAM: 4-Bit Quantization of World Action Models with Action-Subspace Protection}},
  author={Akbari, Arash and Akbari, Arman and Luo, Jingwu and Lei, Yuhao and Gao, Yi and Chen, Weiwei and Zhang, Xuan and Fang, Zhenman and Yuan, Geng and Wang, Yanzhi},
  journal={arXiv preprint arXiv:2609.33269},
  year={2026}
}

@article{hbvla,
  title={{HBVLA: Pushing 1-Bit Post-Training Quantization for Vision-Language-Action Models}},
  author={Yan, Xin and Wan, Zhenglin and Ye, Feiyang and Yu, Xingrui and Du, Hangyu and You, Yang and Tsang, Ivor},
  journal={arXiv preprint arXiv:2602.13710},
  year={2026}
}

@article{actquant,
  author = {Arash Akbari and Arman Akbari and Masih Eskandar and Qitao Tan and Yixiao Chen and Jingwu Luo and Bertha Pangaribuan and Liyun Zhang and Jennifer Dy and Geng Yuan and Xue Lin and Gaowen Liu and Stratis Ioannidis and Yanzhi Wang},
  title={{{ActQuant}: Sub-4-bit Action-Guided Quantization for Vision-Language-Action Models}},
  journal = {arXiv preprint arXiv:2605.24011v1},
  year = {2026}
}

@article{qbdvla,
  title={{Quantize by Doing: Task-Guided Mixed-Precision Quantization of Vision-Language-Action Models}},
  author={Xu, Jiuyi and Hu, Xiao and Chen, Meida and Wang, Song and Ye, Yang and Shi, Yangming},
  journal={arXiv preprint arXiv:2610.38661},
  year={2026}
}

@article{qcrl,
  title={{Recovering Low-Bit Failures in Vision-Language-Action Policies via Quantization-Conditioned Reinforcement Learning}},
  author={Park, Seongmin and Lee, Jaewon and Heo, Yujun and Kim, Yoonsik and Choi, Seheon and Kim, Hyoung-rock and Choi, Jungwook},
  journal={arXiv preprint arXiv:2610.15675},
  year={2026}
}

@article{loopqpipe,
  title={{Quantizing in the Loop: Drift-Aware Ultra-Low-Bit Vision-Language-Action Models}},
  author={Chen, Yanlong and Chamadol, Thongthornpatch and Guo, Yichen and Gao, Yunfei and Liu, Mohan and Wang, Addison Lin and Li, Yawei},
  journal={arXiv preprint arXiv:2611.30178},
  year={2026}
}

@article{sqil,
  title={{Saliency-Aware Quantized Imitation Learning for Efficient Robotic Control}},
  author={Park, Seongmin and Kim, Hyungmin and Kim, Sangwoo and Jeon, Wonseok and Yang, Juyoung and Jeon, Byeongwook and Oh, Yoonseon and Choi, Jungwook},
  journal={arXiv preprint arXiv:2505.15304},
  year={2025}
}

@article{rocoda,
  title={{RoCoDA: Counterfactual Data Augmentation for Data-Efficient Robot Learning from Demonstrations}},
  author={Ameperosa, Ezra and Collins, Jeremy A. and Jain, Mrinal and Garg, Animesh},
  journal={arXiv preprint arXiv:2411.16959},
  year={2024}
}

@article{steerquant,
  title={{SteerQuant: Steering Quantization Error with Action-Guided Scaling in World-Action Models}},
  author={Wang, Yunhan and Wang, Haodong and Liu, Zhiming and Hong, Zicong and Liu, Qianli and Pang, Xiaoyi and Hu, Yangjia and Shou, Quanxin and Miao, Yikun and Guo, Song},
  journal={arXiv preprint arXiv:2609.39056},
  year={2026}
}

@article{laq,
  title={{Don't Lose the Future: Latent-Aware 4-Bit Quantization of World Action Models}},
  author={Guo, Yichen and Chen, Yanlong and Zhang, Xinyue and Liu, Mohan and Zhang, Song and Li, Yawei},
  journal={arXiv preprint arXiv:2611.25614},
  year={2026}
}

@inproceedings{tfmqdm,
  title={{TFMQ-DM: Temporal Feature Maintenance Quantization for Diffusion Models}},
  author={Huang, Yushi and Gong, Ruihao and Liu, Jing and Chen, Tianlong and Liu, Xianglong},
  booktitle={Proceedings of the IEEE/CVF Conference on Computer Vision and Pattern Recognition},
  pages={7362--7371},
  year={2024}
}

@article{efficiencyfidelity,
  title={{Efficiency Meets Fidelity: A Novel Quantization Framework for Stable Diffusion}},
  author={Li, Shuaiting and Deng, Juncan and Wang, Zeyu and Xu, Kedong and Deng, Rongtao and Gu, Hong and Shen, Haibin and Huang, Kejie},
  journal={arXiv preprint arXiv:2412.06661},
  year={2024}
}

@article{newcombe1998paired,
  author = {Robert G. Newcombe},
  title={{Improved confidence intervals for the difference between binomial proportions based on paired data}},
  journal = {Statistics in Medicine}, year = {1998}, volume = {17}, pages = {2635--2650}
}

\appendix
\section{Paired contrast summary}
\label{app:paired}

Table~\ref{tab:paired} collects the primary paired contrasts recomputed from per-episode outcome records. ``A-only'' counts episodes passing under A and failing under B; ``B-only'' is the converse. Intervals are Newcombe method-8 95\% intervals for A$-$B in percentage points unless noted. For the headline single-map and decoupling contrasts, per-task successes (tasks 0--9, five episodes each) show the effects are not carried by one task: Cosmos T1A scored 0/5 on every task against C0's 5/5 on tasks 0--8 and 4/5 on task 9; P1 scored 5/5 on eight tasks and 4/5 on tasks 5 and 7 against C1's 0/5 everywhere; OFT G128S-P lost one episode on each of tasks 1 and 4 and two on task 9 (5/5 elsewhere), while PCA-P scored 0/5 on nine tasks and 1/5 on task 2. Episode-level intervals in the main text do not account for within-task correlation. As a post-hoc descriptive sensitivity check on the ten observed tasks, we resampled whole paired tasks (five episodes each) with replacement and computed exact percentile bounds by convolution of the ten task-level paired differences (no Monte Carlo error): Cosmos T1A versus C0, $-98$pp $[-100,-94]$; P1 versus C1 all-W4, $+96$pp $[+90,+100]$; P1 versus C0, $-2$pp $[-8,+4]$; OFT G128S-P versus PCA-P (both with \texttt{fc2} protected; this contrast changes grouping and symmetry together), $+90$pp $[+82,+98]$. These intervals describe the ten sampled tasks; they do not establish equivalence (the P1--C0 interval is too wide for that) or transfer to new checkpoints, training seeds, or task suites.

\begin{table}[htbp]
\centering
\caption{Primary paired contrasts (LIBERO-Spatial, seed 7 unless noted).}
\label{tab:paired}
\small
\setlength{\tabcolsep}{3pt}
\begin{tabular}{@{}llrrrrl@{}}
\toprule
Contrast (A vs.\ B) & A/B counts & Both & A-only & B-only & Neither & A$-$B pp [95\%] \\
\midrule
OpenVLA bf16 vs.\ W4-all & 41/41 & 36 & 5 & 5 & 4 & 0.0 [$-$12.8, $+$12.8] \\
OFT W4-all vs.\ W4+fc2-prot. & 8/49 & 8 & 0 & 41 & 1 & $-$82.0 [$-$89.7, $-$67.3] \\
OFT g128 W3 (GA) vs.\ +fc2 (GP) & 36/50 & 36 & 0 & 14 & 0 & $-$28.0 [$-$41.7, $-$15.3] \\
OFT pc W3 vs.\ pc W3+fc2 & 0/0 & 0 & 0 & 0 & 50 & 0.0 [$-$7.1, $+$7.1] \\
OFT bf16 vs.\ GP (g128 W3 +fc2) & 50/50 & 50 & 0 & 0 & 0 & 0.0 [$-$7.1, $+$7.1] \\
OFT bf16 vs.\ GA (g128 W3) & 50/36 & 36 & 14 & 0 & 0 & $+$28.0 [$+$15.3, $+$41.7] \\
OFT bf16 vs.\ W4+fc2-prot. (A1) & 50/49 & 49 & 1 & 0 & 0 & $+$2.0 [$-$5.3, $+$10.5] \\
OFT bf16 vs.\ W4-all & 50/8 & 8 & 42 & 0 & 0 & $+$84.0 [$+$69.6, $+$91.7] \\
OFT bf16 vs.\ W2 fc2-only (F) & 50/0 & 0 & 50 & 0 & 0 & $+$100 [$+$89.9, $+$100] \\
Octo L1 FP vs.\ GPTQ draw 1 & 41/43 & 39 & 2 & 4 & 5 & $-$4.0 [$-$14.6, $+$6.2] \\
Octo L1 FP vs.\ GPTQ draw 2 & 41/42 & 38 & 3 & 4 & 5 & $-$2.0 [$-$13.1, $+$9.0] \\
Octo L1 PTQ g128 vs.\ GPTQ d1 & 17/43 & 15 & 2 & 28 & 5 & $-$52.0 [$-$65.3, $-$34.0] \\
Cosmos C0 vs.\ T1 (pooled) & 97/0 & 0 & 97 & 0 & 3 & $+$97 [$+$90.4, $+$99.0] \\
Cosmos C0 vs.\ T1A (seed 7) & 49/0 & 0 & 49 & 0 & 1 & $+$98 [$+$86.9, $+$99.6] \\
Cosmos C0 vs.\ R1 (pooled) & 97/98 & 96 & 1 & 2 & 1 & $-$1 [$-$6.1, $+$3.6] \\
Cosmos C0 vs.\ T1B (seed 7) & 49/50 & 49 & 0 & 1 & 0 & $-$2 [$-$10.5, $+$5.3] \\
Cosmos C0 vs.\ P1 (seed 7) & 49/48 & 47 & 2 & 1 & 0 & $+$2 [$-$7.1, $+$11.6] \\
Cosmos P1 vs.\ C1 all-W4 (seed 7) & 48/0 & 0 & 48 & 0 & 2 & $+$96 [$+$84.2, $+$98.9] \\
OFT bf16 vs.\ G128S-P & 50/46 & 46 & 4 & 0 & 0 & $+$8.0 [$-$0.6, $+$18.8] \\
OFT bf16 vs.\ PCA-P & 50/1 & 1 & 49 & 0 & 0 & $+$98 [$+$86.9, $+$99.6] \\
$\pi_{0.5}$ bf16 vs.\ VLM-only W3 & 49/31 & 31 & 18 & 0 & 1 & $+$36 [$+$22.5, $+$49.6] \\
$\pi_{0.5}$ bf16 vs.\ language W3 & 49/33 & 33 & 16 & 0 & 1 & $+$32 [$+$19.1, $+$45.6] \\
$\pi_{0.5}$ W3-all vs.\ W3-prot. & 30/31 & 26 & 4 & 5 & 15 & $-$2 [$-$13.4, $+$9.5] \\
\bottomrule
\end{tabular}
\\{\footnotesize OFT bf16 contrasts use per-episode outcomes for both arms (reference 50/50). Cosmos pooled rows combine two disjoint 50-episode panels (n=100).}
\end{table}

\section{Notes on measurement and reporting}
\label{app:verification}

\begin{itemize}
\item \textbf{OFT bf16 reference.} Per-episode outcomes were recorded for the Spatial bf16 reference (50/50, zero episode errors), so all contrasts against bf16 are exact paired contrasts. The paired counts are internally consistent with the protection contrasts (GP episode-identical to bf16; \texttt{fc2} rescue 1/0 discordants against bf16; GA 14/0; W4-all 42/0).
\item \textbf{Grouped-RTN control.} The g128 RTN W3 L1-head control scored 18/50 in a first evaluation and 17/50 in a repeat evaluation. Both values are reported at the control's main definitions; some summaries cite the 17-success repeat value alone, and paired contrasts use 17.
\item \textbf{Margin replay.} The corrected replay (71.0\% teacher-forced flips) replaces an earlier implementation (67.6\%) that excluded 64 valid action ids through a padded-vocabulary range error. Only corrected numbers are used as results in the main text; the superseded 67.6\% value is mentioned there only to identify the corrected implementation.
\item \textbf{Terminology.} Several shorthand readings are explicitly not claimed: that flow ties diffusion at W4 inferentially, that OpenVLA W4 is lossless, that GPTQ matches or beats FP, that Cosmos fragility is an early-layer effect, or that position dominates weight geometry in general.
\item \textbf{Derived values.} Two restatements are arithmetic on reported values: Cosmos E2/R1 quantized-element totals ($\approx$1.9B, from the tensor counts in Table~\ref{tab:contract} and Appendix~D) and percentage-point restatements of count differences.
\end{itemize}

\section{Reproducibility checklist}
\label{app:repro}

\begin{itemize}
\item Panels: Spatial seed 7 = tasks 0--9 $\times$ inits 0--4; Cosmos seed 8 = inits 5--9 (disjoint, verified from episode records). Join key is (task, init); every joined arm has exactly 50 episodes on the complete grid. Conditions within a panel share the evaluation seed and initial states; stochastic sampler noise is seeded per evaluation run, and exact random-stream consumption inside each policy stack was not separately controlled beyond the shared seed, so pairing is at the episode level, not a guarantee of identical noise draws after trajectories diverge.
\item Checkpoints: Cosmos Policy LIBERO Predict2-2B (\ckpt{nvidia/Cosmos-Policy-LIBERO-Predict2-2B}); OFT (\ckpt{moojink/openvla-oft}, Spatial and LIBERO-10 fine-tunes); OpenVLA (\ckpt{openvla/openvla-7b-finetuned-libero-spatial}); Octo-Small 1.5 LIBERO fine-tune at step 60,000 and Octo-Base LIBERO fine-tune at step 190,000; $\pi_{0.5}$ openpi LIBERO checkpoint (MuJoCo 2.3.7 evaluation stack; Section~\ref{sec:bounding}). Sampler settings are in Table~\ref{tab:contract}. Exact upstream revision hashes were not pinned in the run records and are not claimed here.
\item Quantizer: per-channel symmetric RTN, $s=\max|w|/q_{\max}$, clip $[-q_{\max},q_{\max}]$, round-half-to-even, fp32 grid arithmetic, dequantized writeback. g128: asymmetric zero-inclusive group-128 (reimplementation verified by exact-equality checks against the reference implementation).
\item Head training: frozen Octo-Small step-60000 features (52,970 windows, cache SHA-256 given in Appendix~E), 30,000 steps, batch 256, AdamW lr $10^{-3}$ cosine; checkpoints at step 30,000 unless noted.
\item GPTQ: sequential layer-wise, 8,192 calibration windows (draw 1 rng 1234; draw 2 rng 2026), g128 asymmetric grid, damping 1\% of mean diagonal; manual forward verified against the Flax module (max difference $1.7\times10^{-6}$).
\item Statistics: Newcombe method-8 implementation validated against previously computed reference values (L1 FP vs.\ W4-head: FP$-$W4 $=+2$pp, $[-12.33,+16.29]$, discordants 7 FP-only / 6 W4-only; the reverse W4$-$FP contrast is $-2$pp, $[-16.29,+12.33]$). Cliff classification uses Bonferroni $z=3.144$ over 30 cells.
\item Acceptance: zero episode errors and a complete grid for every evaluated arm; incomplete attempts contributed no analyzed episodes.
\end{itemize}

\section{Intervention-code legend}
\label{app:legend}

Every code below is defined by its quantized scope at the stated grid; the complement stays at reference precision. ``All'' means every eligible tensor in the policy's contract scope (Table~\ref{tab:contract}). Success counts are seed-7 Spatial unless noted; see the results sections for paired contrasts.

\begin{table}[htbp]
\centering
\caption{Cosmos Policy codes (per-channel RTN unless noted; 454 eligible DiT linears).}
\small
\setlength{\tabcolsep}{3pt}
\begin{tabular}{@{}p{1.4cm}p{11.5cm}@{}}
\toprule
Code & Definition \\
\midrule
C0 & bf16 reference (49/50 seed 7; 48/50 seed 8). \\
C1 & W4 all 454 tensors (0/50 both seeds). \\
C2 & W4 all-but-\texttt{final\_layer.linear} (terminal projection protected; 0/50). \\
C3 & W8 all (49/50). \\
C5 & W4 \texttt{final\_layer.linear} only (50/50 seed 7; 46/50 seed 8). \\
C6 & W4 with \texttt{final\_layer.linear} and final adaLN modulation protected (0/50); broader protection than C2. \\
C7E & W4 early partition: embedders + blocks 0--26 (435 tensors, 96\% of elements; 0/50). Not an ``early-layer'' effect; see E1/E2. \\
C7L & W4 late partition: block 27 + final (48/50). \\
E1 & W4 embedders only (3 tensors; 0/50). \\
E2 & W4 blocks 0--26 with embedders at bf16 (432 tensors; 49/50). \\
T1 & W4 \texttt{t\_embedder} only (\texttt{t\_embedder.1.linear\_1/2}, 2 tensors, 16,777,216 elems; 0/100 pooled). \\
T1A & W4 \texttt{t\_embedder.1.linear\_1} only (1 tensor, 4,194,304 elems; 0/50, seed 7). \\
T1B & W4 \texttt{t\_embedder.1.linear\_2} only (1 tensor; 50/50, seed 7). Not sufficient. \\
P1 & W4 all-but-\texttt{t\_embedder.1.linear\_1} (453 tensors quantized, \texttt{linear\_1} protected; 48/50, seed 7). Map-level rescue. \\
X1 & W4 \texttt{x\_embedder} only (1 tensor, 147,456 elems; 99/100 pooled). \\
R1 & W4 all-but-embedders (451 tensors; 98/100 pooled). Complement of E1 inside C1. \\
WQ1--4 & W4 matched 7-block windows, 112 tensors each (50/48/50/50). \\
G4 / G4P & Group-128 W4 all (49/50) / group-128 W4 all-but-final (49/50). \\
W6 / W5 & Per-channel bit-width arms (50/50, 49/50); with C1 they bracket the cliff between W5 and W4. \\
\bottomrule
\end{tabular}
\end{table}

\begin{table}[htbp]
\centering
\caption{OFT, Octo, and generic codes.}
\small
\setlength{\tabcolsep}{3pt}
\begin{tabular}{@{}p{1.6cm}p{11.3cm}@{}}
\toprule
Code & Definition \\
\midrule
bf16 & OFT reference-precision arm (50/50, seed 7, per-episode outcomes recorded). \\
A1 & OFT W4-all with \texttt{fc2} restored to bf16 (49/50). \\
A2 & OFT LIBERO-10 scope-matched RTN on the 437 NF4-scope model linears (45/50). \\
GA & OFT group-128 W3, all 442 tensors in the benchmark scope quantized (36/50). \\
GP & GA with \texttt{fc2} protected (441 quantized; 50/50). Shared 441 tensors bitwise identical to GA. \\
$C_{\mathrm{GP}}$ & OFT per-channel W3 on the GP 441-tensor list with \texttt{fc2} protected (0/50). \\
G128S-P & OFT group-128 symmetric W3 on the GP 441-tensor list with \texttt{fc2} protected (46/50). \\
PCA-P & OFT per-channel asymmetric W3 on the GP 441-tensor list with \texttt{fc2} protected (1/50). \\
F & OFT W2 \texttt{fc2}-only (1 tensor; 0/50). \\
W2-A / W2-AP & OFT W2 all-scope / W2 all with \texttt{fc2} protected (both 0/50). \\
pc & Per-channel symmetric RTN grid (see Method). \\
B1 & Native Octo open-loop block screen (2,048 validation windows; selects \texttt{Dense\_1}). \\
B2 & Native Octo W4 head with \texttt{Dense\_1} restored (23/50). \\
B3 & Native Octo W4 \texttt{Dense\_1} only (0/50). \\
H / HP & Retrained-head scope: head-only quantized / head quantized with output projection protected. \\
seed 0 / seed 1 & Head-training seeds (diffusion replicated at seed 1). \\
W$b$ & $b$-bit weight grid (W2 is ternary under the symmetric grid). \\
g128 / g32 & Grouped grid with group size 128 / 32; g128 arms are asymmetric zero-inclusive unless explicitly labeled symmetric (e.g.\ G128S-P). \\
RTN & Round-to-nearest to the stated grid, no calibration. \\
PTQ & Post-training quantization (here: RTN or GPTQ applied to a trained checkpoint). \\
GPTQ & Calibration-aware sequential layer-wise PTQ (Appendix~E). \\
QAT & Quantization-aware training with straight-through estimator (Appendix~E). \\
STE & Straight-through estimator: quantized forward, identity backward. \\
FP & Reference precision (bf16 or FP32 per checkpoint; Table~\ref{tab:contract}). \\
NF4 & 4-bit NormalFloat codebook (deployable-recipe context only). \\
pp & Percentage points of paired success difference. \\
CCE & Cross-entropy over discrete action-token bins (OpenVLA). \\
DiT / EDM & Diffusion transformer / EDM sampler (Cosmos: 5 denoising steps). \\
\bottomrule
\end{tabular}
\end{table}

\section{GPTQ and QAT reproducibility details}
\label{app:recovery-details}

Both recovery methods act on the retrained Octo L1 head only (backbone at FP): \texttt{Dense\_in} $384\to256$, three residual blocks $256\to1024\to256$, \texttt{Dense\_out} $256\to28$; 1,678,336 eligible elements of 1,683,996 total parameters (biases and norm parameters are never quantized). Training and calibration use the frozen Octo-Small step-60000 feature cache (52,970 windows; SHA-256 \texttt{ba3459f9049e57ea63d64a798a8b6dd8089b1531bcb27db14a0c8d7966ea5bb7}): 45,671 training windows after dropping 1,146 padded-tail windows, and 6,153 validation windows from a fixed held-out trajectory set. Evaluation is the 50-episode Spatial seed-7 panel. Recovery gates ($\geq$35 successes and $\geq$5 net successes over the g128 PTQ control) were specified before the PTQ control result was evaluated.

\paragraph{GPTQ.} Source checkpoint: the FP L1 head (training seed 0) at step 30,000. Grid: asymmetric zero-inclusive group-128 at W3, matched to the PTQ/QAT grid. Here $L=2^{3}-1=7$ is the maximum integer code, not the number of levels: codes run $q\in\{0,\ldots,7\}$ (eight levels). Per group, with $m=\min(\min w,0)$ and $M=\max(\max w,0)$, the scale is $s=\max((M-m)/L,\,10^{-8})$, the zero point is $z=\mathrm{clip}(\mathrm{round}(-m/s),0,L)$, codes are $q=\mathrm{clip}(\mathrm{round}(w/s)+z,0,L)$ with round-half-to-even before adding $z$, and reconstruction is $\hat w=s(q-z)$. Group scales and zero points are computed once from the original weights (static scales). For each layer in the order \texttt{Dense\_in}, \texttt{ResBlock\_0..2/Dense\_0}, \texttt{Dense\_1}, \texttt{Dense\_out}, inputs are recomputed by forwarding the calibration set through the partially quantized head, so each layer sees the output distribution of the already-quantized prefix. The Hessian is $H = 2XX^{\top}$ in float64 with damping $0.01 \times \mathrm{mean}(\mathrm{diag}(H))$ added to the diagonal; error compensation uses the Cholesky factor of $H^{-1}$ with columns processed in natural order (no activation ordering, no block lazy-batching). Calibration: 8,192 windows drawn without replacement from the 52,970-window cache (NumPy RNG 1234 for draw 1, 2026 for draw 2). One caveat: the draw samples the full cache and does not apply the train/validation trajectory mask, so validation windows are eligible for calibration; calibration uses features only, never action labels, and both draws are reported. A manual NumPy forward was verified against the Flax module before quantization (max difference $1.7\times10^{-6}$ on 64 windows). Per-layer output MSE under GPTQ was approximately half the RTN value on the same inputs. Quantized heads are evaluated by loading the reconstructed GPTQ weights and computing in full precision (no re-quantization at evaluation).

\paragraph{QAT.} From-scratch retraining matched to the head-training protocol: 30,000 steps, batch 256, AdamW with weight decay $10^{-4}$ and a warmup-cosine schedule (linear warmup 0 to $10^{-3}$ over 200 steps, cosine decay to 0 at step 30,000); Adam moment parameters are the library defaults. Loss is mean L1 on the normalized action chunk. Fake quantization applies from step 1 to eligible kernels only, with FP master weights: the forward pass uses $w + \mathrm{stop\_gradient}(\mathrm{deq}(w) - w)$, an identity straight-through estimator with no gradient clipping, no learned scales, and no exponential moving average. Group scales are dynamic, recomputed from the current master weights at every forward pass (per-group min/max, zero-inclusive, same $L=7$ maximum-code grid as above: codes $0$--$7$, $s=\max((M-m)/7,10^{-8})$, $z=\mathrm{clip}(\mathrm{round}(-m/s),0,7)$). Biases, normalization parameters, and activations remain at FP. Checkpoints are saved every 5,000 steps; validation is computed on the deployed (quantized) weights, and the step-30,000 checkpoint is evaluated. Initialization and data order match the FP head training by seed (seeds 0 and 1). At evaluation the trained master weights are quantized once with the same g128 recipe; the reconstructed weights are then evaluated with full-precision computation.

\paragraph{Untested variants.} Calibration buffer-size sensitivity (only 8,192 windows tested; draw sensitivity is measured: 43 versus 42), GPTQ activation-ordering or block-size variants, QAT learning-rate or STE variants (single recipe), and W2 recovery were not evaluated. The summary reported here is the $\approx$2$\times$ per-layer MSE reduction relative to RTN; per-layer values are available from the corresponding author on request.

\section{Record coverage and reproducibility}
\label{app:records}

All paired numbers were recomputed from per-episode outcome records joined on (task, initialization); every joined arm has exactly 50 episodes on the complete $10\times5$ grid with zero episode errors. Table~\ref{tab:records} summarizes coverage by policy family and flags the records whose scope is narrower than the main panels. The per-episode outcomes, evaluation seeds, tensor-scope definitions, and analysis scripts are available from the corresponding author on request; no public repository is claimed here.

\begin{table}[htbp]
\centering
\caption{Record coverage by policy family.}
\label{tab:records}
\small
\setlength{\tabcolsep}{3pt}
\begin{tabular}{@{}p{2.6cm}p{6.2cm}p{4.6cm}@{}}
\toprule
Family & Records & Coverage / limitations \\
\midrule
Cosmos & Per-episode outcomes for all reported conditions on their respective panels; sampler-state replay records for the C2 background, kept separate & C0, C1, C5, T1, X1, and R1 have results on both panels; T1A, T1B, and P1 use seed 7 only. \\
OFT & Per-episode outcomes for Spatial and LIBERO-10 arms, including the bf16 reference & Complete; all bf16 contrasts are episode-paired. \\
Native Octo & Per-episode outcomes and action diagnostics & Complete for rollouts; the B1 screen uses validation features, not episodes. \\
Octo heads & Per-episode outcomes and training records for retrained heads, GPTQ, and QAT & Complete, except QAT seed 1 has no seed-matched FP comparison (flagged in text). \\
$\pi_{0.5}$ & Per-episode outcomes for isolation arms and the cadence bridge & Complete for the reported contrasts. \\
OpenVLA & Per-episode rollout outcomes; teacher-forced margin-replay records & Replay covers step-zero initial observations only (30 records, inits 0--2); small linkage cells ($n=2$--3) are flagged in text. \\
\bottomrule
\end{tabular}
\end{table}

Two reporting choices deserve emphasis. First, the g128 PTQ control scored 18/50 in a first evaluation and 17/50 in a repeat evaluation; both values are reported and paired contrasts use 17. Second, deployable-recipe arms (NF4, torchao int4) are context only: their memory figures come from packed-recipe measurements and do not transfer to fake-quantized arms.

\section{Open questions and next experiments}
\label{app:questions}

Table~\ref{tab:questions} lists ten open questions arising from the results above and their status. ``Answered'' means this manuscript settles it; ``planned'' means a prespecified experiment has not yet been run and is not reported as a result. Every OFT contrast against bf16 uses a paired reference run with full per-episode records (50/50).

\begin{table}[htbp]
\centering
\caption{Open questions and their status.}
\label{tab:questions}
\scriptsize
\setlength{\tabcolsep}{3pt}
\begin{tabular}{@{}p{0.7cm}p{6.4cm}p{6.3cm}@{}}
\toprule
\# & Question (short form) & Status \\
\midrule
Q1 & Split Cosmos \texttt{linear\_1}/\texttt{linear\_2}; step-aware interventions & Answered for the split: \texttt{linear\_1} alone sufficient (T1A 0/50), \texttt{linear\_2} alone not sufficient (T1B 50/50), protect-\texttt{linear\_1} rescues in the all-but-\texttt{linear\_1} background (P1 48/50), all seed 7. Step-aware mitigation framed against $\Omega$-QVLA in Related Work; sampler/step sweep planned (Q10). \\
Q2 & Decouple OFT W3 grouping from asymmetry & Answered for protected recipes: G128S-P 46/50, PCA-P 1/50 (same 441-tensor list, \texttt{fc2} protected); both grouped protected recipes recovered and neither per-channel protected recipe did. Matched unprotected cross-cells not yet evaluated. \\
Q3 & Flow/L1 second training seed; multi-seed paired reporting & Planned: two 30,000-step retrains and a bit-width re-evaluation under the same predeclared gate and cliff criteria. \\
Q4 & LIBERO Object/Goal/Long + LIBERO-Plus perturbations & Planned extension; Spatial-only scope is stated throughout, and perturbed evaluation is discussed in Related Work. \\
Q5 & GPTQ/QAT hyperparameters; calibration sensitivity & Answered in Appendix~E (draw sensitivity measured; buffer-size sensitivity planned). \\
Q6 & OpenVLA multi-step teacher forcing & Partially answered: per-dimension and margin-conditioned flip rates on the 30 step-zero records are reported in Section~\ref{sec:bounding}. True multi-step trajectory replay requires additional rollouts and has not been run. \\
Q7 & Release per-episode outcomes and seeds & Coverage summarized in Appendix~F; outcomes, seeds, scope definitions, and analysis scripts are available from the corresponding author on request. \\
Q8 & Activation-quantization controls (W4A4/W4A8) & Planned; the weight-only fake-quantization scope is stated as a limitation. \\
Q9 & Jacobian/Fisher directional probes for $\delta a \approx J\Delta W x$ & Partially answered: the direction was fitted as the normalized sum of per-teacher mean gradients of the gripper close margin over 382 expert first-close training windows (L1 and flow heads, task-equal weighting), then applied as a synthetic readout perturbation in held-out diffusion heads. On diffusion seed 1 (50 episodes, inits 5--9, 600 states), the primary estimand---episode gripper-close fraction under $+v$ minus the mean under eight norm-matched random directions, task-mean---was $+0.176$ (task-t95 $[0.122, 0.230]$; every random direction beaten by 0.173--0.178; $+v$ versus sham $+0.175$, $-v$ versus sham $-0.066$). Support-screened gain-matched controls (eight directions matched in first-layer gain at equal input dose) gave a margin response advantage of $+0.0366$ (task-t95 $[0.0110, 0.0622]$) at half dose. This is a synthetic direction-response result, not behavioral recovery. The student-level claim was not earned: mechanism-guided compact distillation scored 42/50 vs.\ 44/50 for tail-balanced distillation (added-value criterion not met). The predeclared first-12-replan rescue test remains incomplete. \\
Q10 & Cosmos sampler/step-count persistence & Partially answered (first-call replay; $\pi_{0.5}$ step ablation); Cosmos sampler/step sweep planned with Q1. \\
\bottomrule
\end{tabular}
\end{table}

\end{document}